\documentclass[final,5p,times,twocolumn,authoryear]{elsarticle}

\usepackage{amssymb}
\usepackage{amsmath}
\usepackage{dsfont}
\usepackage{amsthm}

\usepackage{makecell}
\usepackage{lineno}

\usepackage{float}
\usepackage{graphicx}
\usepackage{array}
\usepackage{booktabs}
\usepackage{multirow}
\usepackage[table]{xcolor}
\usepackage{colortbl}

\usepackage{algorithm}
\usepackage{algpseudocode}

\biboptions{authoryear}

\usepackage[colorlinks=true, linkcolor=blue, citecolor=blue,
            urlcolor=blue]{hyperref}
\hypersetup{
  pdftitle={ACuRe: Adaptive Curvature-Aware Rewiring for Heterophilic
    Node Classification},
  pdfauthor={Truong Viet Vu, Ngo Hoang Tu, Tran Thien Thanh, Vo Nguyen Quoc Bao, and Nguyen Thai Anh}
}
\usepackage{xurl}
\usepackage[capitalize]{cleveref}
\crefname{figure}{Fig.}{Figs.}
\Crefname{figure}{Fig.}{Figs.}

\newcommand{\acure}{{\upshape\textsc{ACuRe}}}

\journal{Neural Networks}

\begin{document}

\begin{frontmatter}

\title{ACuRe: Adaptive Curvature-Aware Rewiring for Heterophilic Node Classification}

\author[inst1]{Truong Viet Vu}\ead{vu.2274802011045@vanlanguni.vn}
\author[inst1]{Ngo Hoang Tu}
\ead{tu.nh@vlu.edu.vn}
\author[inst2]{Tran Thien Thanh}
\ead{thanh.tran@ut.edu.vn}
\author[inst1]{Vo Nguyen Quoc Bao}
\ead{bao.vnq@vlu.edu.vn}
\author[inst1]{Nguyen Thai Anh\corref{cor1}}\ead{anh.nt@vlu.edu.vn}
\cortext[cor1]{Corresponding author.}

\affiliation[inst1]{
  organization={Faculty of Information Technology, Van Lang
  School of Technology, Van Lang University},
  city={Ho Chi Minh City},
  postcode={70000},
  country={Vietnam}
}

\affiliation[inst2]{
  organization={Institute of Information Technology and
  Electrical-Electronics Engineering, Ho Chi Minh City University of
  Transport},
  city={Ho Chi Minh City},
  postcode={70000},
  country={Vietnam}
}
\begin{abstract}
Message-passing graph neural networks often struggle on heterophilic graphs because adjacent nodes can provide incompatible evidence and structural bottlenecks can restrict information flow. We propose \acure, an adaptive curvature-aware rewiring framework that combines structural and semantic edge evidence and infers latent edge roles from a Gaussian mixture whose size is selected by the Bayesian information criterion. \acure\ learns edge reliability together with node-wise fusion of three views: the original graph, the rewired graph, and a hop-separated expert that receives a node-level curvature profile. Iterative pseudo-label refinement updates the semantic evidence and partition during training. We evaluate \acure\ on five heterophilic benchmarks and the homophilic Cora control, using 15 runs for each heterophilic dataset and three runs for Cora. With GCN, GATv2, FAGCN, and GraphSAGE backbones, \acure\ improves on its matched vanilla backbone in all 20 heterophilic comparisons, by 0.97 to 31.07 points, and every improvement remains significant after Holm adjustment. Across all evaluated methods, \acure\ variants achieve the highest and second-highest means on all five heterophilic datasets. On Roman-Empire, component ablations of \acure-GCN attribute most of its gain to the curvature-profiled expert view, whereas random edits with a matched budget or candidate domain lower its accuracy by at most 0.44 points.
\end{abstract}



\end{frontmatter}


\section{Introduction}\label{sec:intro}

Graph-structured data arise in many domains where entities interact through explicit relations, including citation networks, web graphs, biological systems, and social platforms. Graph neural networks (GNNs) learn node representations from such data by passing messages along edges and aggregating them at each node. The graph convolutional network (GCN), the graph attention network (GAT), and many related message-passing architectures follow this principle~\citep{kipf2016semi,velivckovic2017graph,hamilton2017inductive,xu2018powerful}. Much of their success has been attributed to homophily, the tendency of connected nodes to share labels or have similar features, so that aggregating over a neighborhood reinforces the signal of each node~\citep{zhu2020beyond}. On heterophilic graphs, adjacent nodes often have dissimilar features or belong to different classes, and aggregation can then mix evidence that points in different directions~\citep{zhu2020beyond,pei2020geom,platonov2023critical}. Heterophily-specific architectures respond to this problem by changing how messages are aggregated~\citep{chien2020adaptive,bo2021beyond,lim2021large,luan2022revisiting}, whereas graph-rewiring methods change the graph along which messages travel~\citep{topping2021understanding,nguyen2023revisiting,bi2024make}.

The difficulty is not only semantic, because message passing is also limited by the structure of the graph itself, even when neighbors carry compatible information. Stacking many layers leads to \emph{over-smoothing}, in which node representations become increasingly indistinguishable as depth grows~\citep{li2018deeper,oono2019graph,rusch2023survey}. A second limitation, known as \emph{over-squashing}, arises when information from distant nodes must pass through a few narrow connections~\citep{alon2020bottleneck,topping2021understanding,di2023over}. The receptive field of a node grows rapidly with depth, yet its content must be compressed into fixed-size vectors at these bottlenecks, so part of the long-range information is lost. Rewiring also offers a direct remedy for this problem, since it can add connections around bottlenecks, remove less useful edges, or reweight message-passing paths. Such edits help only if the bottlenecks are located correctly, and discrete Ricci curvature is well suited to this task. Curvature assigns each edge a value that reflects how densely the neighborhoods of its two endpoints are interconnected. Strongly negative values mark edges that bridge sparsely connected regions, whereas positive values mark edges inside dense clusters~\citep{topping2021understanding,nguyen2023revisiting,fesser2024mitigating}.

However, curvature-based rewiring still faces three challenges when it is applied to heterophilic node classification. First, curvature is a structural signal and does not by itself describe whether the endpoints of an edge are semantically compatible. Treating every low-curvature edge as equally useful for expansion, or every high-curvature edge as equally suitable for removal, can be inappropriate on heterophilic graphs. Second, many rewiring methods rely on manually specified iteration counts, thresholds, or edit budgets. Their reported performance can therefore depend strongly on method-specific tuning, so that improvements are difficult to attribute to the rewiring rule itself~\citep{tori2025effectiveness}. Third, a single graph-wide rewiring decision may not benefit all nodes equally, because some nodes require additional structural information, whereas others rely more strongly on their original neighborhoods or local features. These observations motivate a framework that combines structural and semantic evidence, adapts the partition to the observed edge distribution, and controls the influence of rewiring.

To address these challenges, we propose \acure, an adaptive curvature-aware rewiring framework for heterophilic node classification. Its central idea is to let structure and semantics decide together how the graph should change. For each edge, curvature indicates whether the edge lies inside a well-connected region or across a bottleneck, and the similarity of its endpoints indicates whether the connection is semantically compatible. Rather than fixing in advance how many kinds of edges exist, \acure\ fits a Gaussian mixture model (GMM) to this joint evidence and lets the Bayesian information criterion (BIC) choose the number of components. The resulting groups are then interpreted asymmetrically, so that dissimilar edges crossing bottlenecks mark where the neighborhood should be expanded, whereas dissimilar edges inside densely connected regions become candidates for removal. Fixed limits at the graph and node levels, shared by all datasets, keep these edits bounded, so the mixture never dictates the edit budget.

The rewired graph does not remain fixed after preprocessing but continues to adapt during training. A learnable gate decides how much each retained or added edge contributes to message passing, and the semantic evidence is revisited as the predictions of the model become more reliable. Because no single topology suits every node, \acure\ also retains the original graph as an active view. A node-wise router weighs the original view, the gated rewired view, and a hop-separated expert view that carries a summary of the curvature around each node. Each node can thus rely on the rewired structure only where it improves the prediction for that node.

\begin{figure*}[t]
\centering
\includegraphics[width=0.95\linewidth]{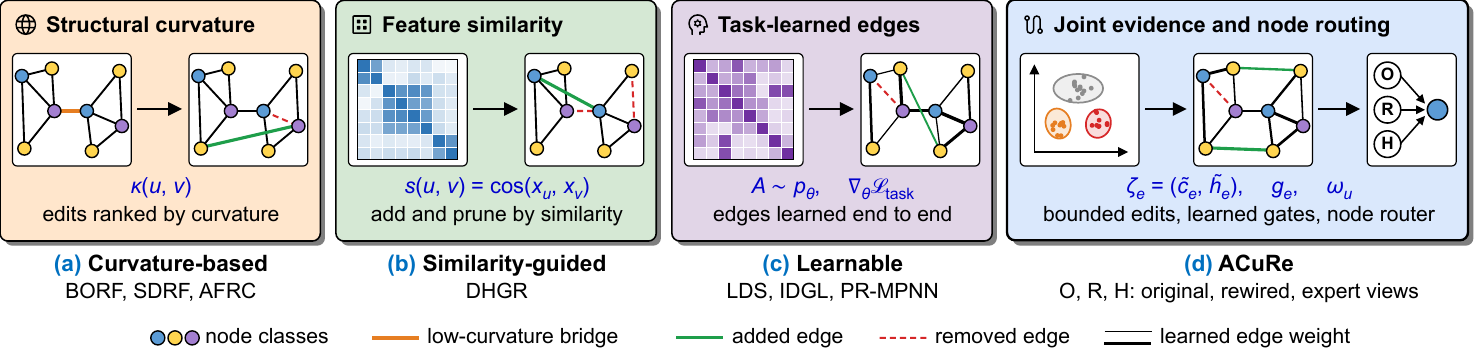}
\caption{Representative graph-rewiring paradigms and the components that \acure\ combines.}
\label{fig:taxonomy}
\end{figure*}

In \Cref{fig:taxonomy}, \acure\ is positioned relative to three representative rewiring paradigms, and the curvature-based panel lists Batch Ollivier--Ricci Flow (BORF), Stochastic Discrete Ricci Flow (SDRF), and Augmented Forman--Ricci curvature (AFRC) rewiring; these methods rely on Ollivier--Ricci, Balanced Forman, and AFRC signals, respectively~\citep{nguyen2023revisiting,topping2021understanding,fesser2024mitigating}. Deep Heterophily Graph Rewiring (DHGR) represents similarity-guided rewiring~\citep{bi2024make}, and Learning Discrete Structures (LDS), Iterative Deep Graph Learning (IDGL), and Probabilistically Rewired Message-Passing Neural Networks (PR-MPNN) represent learnable rewiring~\citep{franceschi2019learning,chen2020iterative,qian2024probabilistically}. Curvature-based methods provide an explicit bottleneck prior but commonly use topology alone to determine graph edits. Similarity-guided methods exploit semantic compatibility without modeling curvature, and learnable rewiring optimizes graph modifications for a downstream task. \acure\ combines these principles in a single adaptive framework. In the \acure\ panel, $\mathrm O$, $\mathrm R$, and $\mathrm H$ denote the original, rewired, and hop-separated expert views combined by the node router.

The main contributions of this work are as follows:
\vspace{-0.23cm}
\begin{itemize}
\item We introduce a task-aware curvature--homophily representation that preserves the two signals as complementary dimensions. A BIC-selected GMM adapts the partition complexity and distinguishes bridge and removal roles through operation-specific structural--semantic priorities.
\item We develop a constrained topology-construction procedure that generates candidate connections around identified bridges and prevents uncontrolled graph modification through graph-level and node-level edit limits. The edited topology is coupled with a learnable edge gate so that active edges contribute unequally to message passing.
\item We couple iterative pseudo-label refinement with a label-free node-wise router over the original, rewired, and hop-separated expert views. The expert receives a node-level curvature profile, extending the role of curvature from edge editing to node classification.
\item We evaluate the framework with four backbones against their matched vanilla counterparts, established heterophily-aware architectures, three curvature-based rewiring baselines, a learnable-rewiring baseline, five alternative expert-view designs, component ablations with budget- and domain-matched random edits, BIC and gate diagnostics, and 15-run sensitivity experiments.
\end{itemize}

The remainder of this paper is organized as follows. \Cref{sec:related} reviews heterophilic graph learning and curvature-based, similarity-guided, and learnable rewiring approaches. \Cref{sec:method} presents curvature--homophily joint scoring, BIC-adaptive partitioning, constrained candidate generation, differentiable edge gating, iterative pseudo-label refinement, and node-wise three-view fusion. \Cref{sec:experiments} reports the comparative evaluation, the expert-view design comparison, ablation and sensitivity studies, and partition and gate diagnostics. Finally, \Cref{sec:conclusion} summarizes the main findings and outlines future directions.
\section{Related Work}\label{sec:related}

\subsection{Heterophily-Aware Node Classification}\label{sec:rel-hetero}

Most message-passing GNNs aggregate information only from the immediate neighbors of each node in the observed graph. This inductive bias is effective when adjacent nodes carry compatible information, but it can be restrictive when graph proximity
and semantic similarity are weakly aligned. Heterophily-aware models address this limitation by modifying the propagation range, separating neighborhood channels, or preserving high-frequency information. Geom-GCN constructs latent geometric neighborhoods instead of relying only on observed one-hop neighbors~\citep{pei2020geom}. MixHop combines multiple powers of the adjacency matrix~\citep{abu2019mixhop}, whereas H$_2$GCN, a higher-order heterophily-aware GCN, separates ego, one-hop, and two-hop representations before combining them~\citep{zhu2020beyond}. The generalized PageRank GNN (GPR-GNN) learns its propagation coefficients, enabling data-dependent combinations of different propagation depths~\citep{chien2020adaptive}. The frequency-adaptive graph convolutional network (FAGCN) uses signed attention to retain high-frequency components that can be useful under heterophily~\citep{bo2021beyond}. LINKX instead processes node features and graph structure through separate multilayer perceptrons (MLPs), reducing its dependence on neighborhood homophily~\citep{lim2021large}.

General-purpose architectural developments are also relevant to this setting, although they were not designed specifically for heterophily. The original GAT (GATv1) and its dynamic-attention successor GATv2 learn attention over observed edges, with GATv2 addressing the static-attention limitation of the original formulation~\citep{velivckovic2017graph,brody2021attentive}. Graph Convolutional Network II (GCNII) uses initial residual connections and identity mapping to support deeper propagation while limiting representation degradation~\citep{chen2020simple}. These architectures alter how a given topology is used, whereas graph rewiring changes the topology or its effective edge weights, so the two design axes are related but conceptually distinct.

Heterophily is also heterogeneous within a single graph, and nodes whose local homophily departs from the graph-wide level can exhibit markedly different generalization behavior, so a single global propagation rule need not be equally appropriate everywhere~\citep{loveland2024performance}. Moreover, the effect of heterophily depends on class-conditional neighborhood patterns, node degree, and neighborhood inconsistency rather than on a single scalar homophily ratio~\citep{wang2024understanding}. These findings motivate node-specific control of structural intervention, because the value of a rewired view can vary across nodes even when the graph-level edit mechanism is shared.

Evaluation methodology is especially important under heterophily, and \citet{luan2022revisiting} showed that conclusions can depend on the chosen notion of homophily and on post-aggregation similarity. \citet{platonov2023critical} identified duplicate-node leakage and other limitations in several widely used benchmarks and introduced a more controlled collection of heterophilic datasets, which our evaluation uses.

\subsection{Discrete Curvature and Structural Rewiring}\label{sec:rel-curv}

Discrete Ricci curvature summarizes the local geometry surrounding an edge and has become a prominent signal for identifying message-passing bottlenecks. Ollivier--Ricci curvature compares probability measures around adjacent nodes through the Wasserstein distance~\citep{ollivier2009ricci,lin2011ricci}. Its transport computation can be expensive when repeated over large edge sets. Forman--Ricci curvature provides a combinatorial alternative~\citep{forman2003bochner,sreejith2016forman}, and AFRC incorporates short-cycle information to better characterize graph regions associated with over-squashing and over-smoothing~\citep{fesser2024mitigating}. These curvature notions provide structural evidence; they do not, by themselves, determine whether an edge is semantically useful for the task.

Curvature-based rewiring uses this geometric information to modify message-passing paths. SDRF targets low-curvature bottlenecks with a Balanced Forman-type signal and adds supporting edges around them~\citep{topping2021understanding}. BORF uses Ollivier--Ricci curvature to add connections around negatively curved regions and remove edges associated with highly positive curvature~\citep{nguyen2023revisiting}. AFRC-based rewiring replaces the more expensive transport-based signal with AFRC and provides scalable curvature-guided heuristics~\citep{fesser2024mitigating}. Spectral and resistance-based approaches offer other structural criteria: first-order spectral rewiring targets spectral connectivity~\citep{karhadkar2022fosr}, effective-resistance rewiring addresses bottlenecks through resistance reduction~\citep{black2023understanding}, and DiffWire learns spectral rewiring objectives related to the Lov{\'a}sz bound~\citep{arnaiz2022diffwire}.

Recent reassessments indicate that the apparent effectiveness of curvature-based rewiring depends not only on the chosen graph statistic but also on candidate construction, edit budgets, method-specific hyperparameters, and downstream model configuration~\citep{tori2025effectiveness}. Consequently, comparisons between rewiring methods should be interpreted under explicitly reported edit constraints and matched backbone settings.

\subsection{Similarity-Guided and Learnable Rewiring}\label{sec:rel-diff}

Similarity-guided rewiring methods use node features, labels, or neighborhood statistics to estimate whether an edge is compatible with the learning task. DHGR compares neighborhood label and feature distributions to add semantically compatible edges and prune incompatible ones~\citep{bi2024make}. Such methods directly address semantic mismatch, but they do not encode structural bottlenecks through curvature. Conversely, topology-only curvature methods can identify weakly connected regions without determining whether their edges are semantically informative. Combining the two sources of evidence is thus useful, but their roles in edge addition and removal need not be symmetric.

Learnable rewiring, studied in the graph-structure-learning literature, treats topology as a task-dependent object. LDS learns a distribution over graph edges by bilevel optimization~\citep{franceschi2019learning}. IDGL alternates between updating graph structure and node representations~\citep{chen2020iterative}, and NeuralSparse learns a discrete graph sparsifier~\citep{zheng2020robust}. PR-MPNN uses differentiable subset sampling to learn probabilistic graph modifications and studies their effect on expressivity and long-range propagation~\citep{qian2024probabilistically}. These approaches provide flexible task-driven structure learning, but their candidate distributions are not organized around a curvature-based bottleneck prior.

\subsection{Positioning of \acure}\label{sec:rel-position}

\acure\ builds on the three rewiring paradigms reviewed above without treating them as interchangeable. From curvature-based rewiring, it inherits a prior on where bottlenecks lie, although curvature alone never decides which edges change. Semantic compatibility between endpoints, the central concern of similarity-guided rewiring, enters as a second coordinate and is read against the local geometry rather than in isolation. Learnable rewiring contributes the view that the task should shape the topology. In \acure, however, every edit stays within interpretable curvature--homophily candidates and explicit edit limits. The expert view follows the neighborhood-separation principle of heterophily-aware architectures~\citep{abu2019mixhop,zhu2020beyond} and adds a node-level curvature profile. Curvature enters \acure\ at two levels, guiding how edges are partitioned and edited and informing how individual nodes are classified.
\section{Proposed Method}\label{sec:method}

\subsection{Overview}\label{sec:m-overview}

\begin{figure*}[t]
\centering
\includegraphics[width=0.95\linewidth]{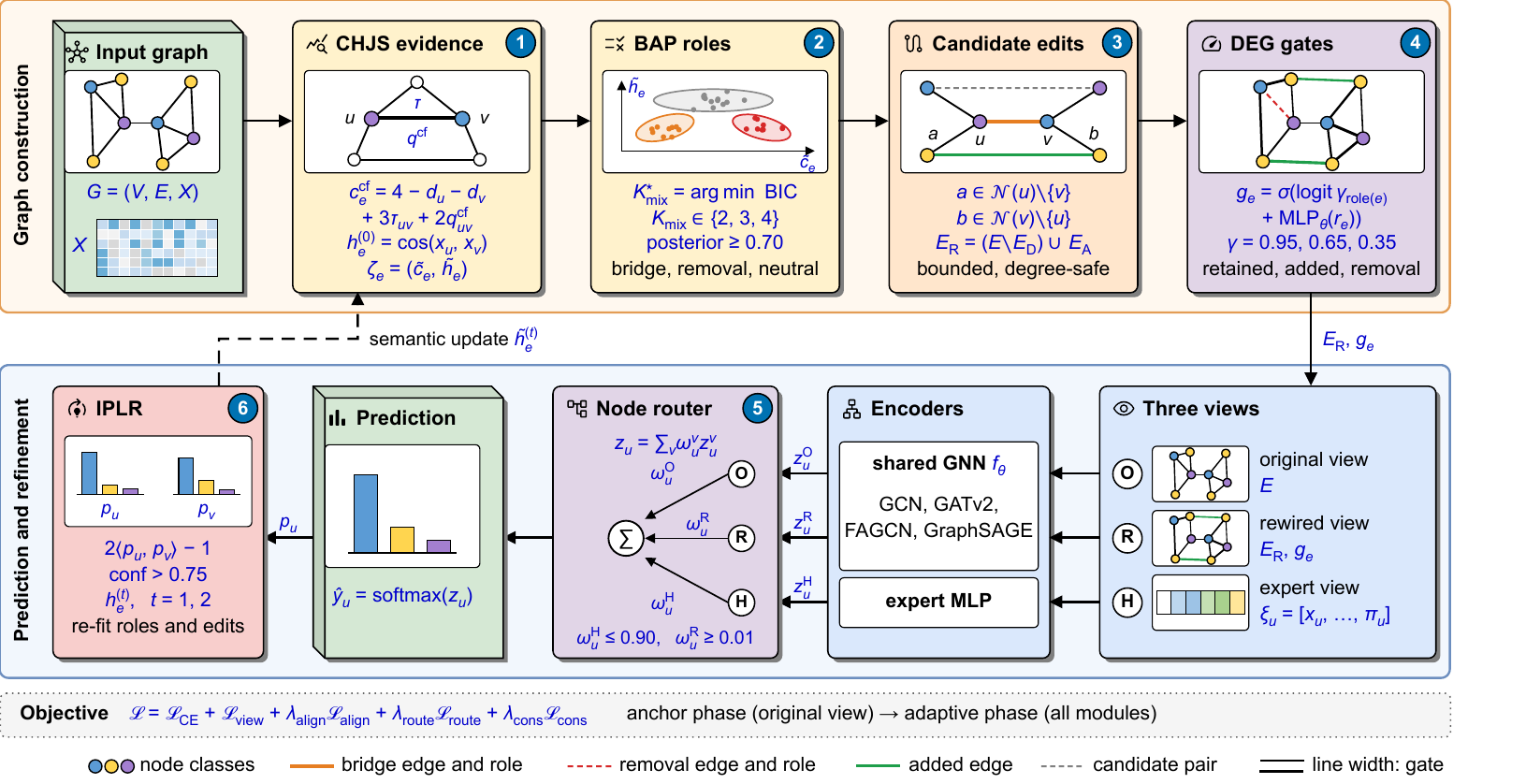}
\caption{Overview of the \acure\ framework.}
\label{fig:overview}
\end{figure*}

\Cref{fig:overview} gives an overview of \acure\ and of the information flow between its four principal modules, Curvature--Homophily Joint Scoring (CHJS, \cref{sec:m-chjs}), BIC-Adaptive Partitioning (BAP, \cref{sec:m-bap}), Differentiable Edge Gating (DEG, \cref{sec:m-deg}), and Iterative Pseudo-Label Refinement (IPLR, \cref{sec:m-iplr}). Constrained candidate generation (\cref{sec:m-cand}) connects the partition to the gated topology, and node-wise three-view fusion (\cref{sec:m-fusion}) produces the final prediction. Starting from an undirected input graph, \acure\ identifies distinct structural--semantic edge roles, proposes constrained topology edits, and learns how strongly the resulting edges should contribute to message passing. During training, confidence-aware pseudo-labels update the semantic evidence, and a node-wise router combines predictions from the original graph, the gated rewired graph, and a hop-separated expert view. \Cref{alg:acure} summarizes the complete training procedure, from edge scoring to checkpoint selection.

The design separates three decisions that are often conflated in graph rewiring. First, edge evidence determines the structural--semantic role of each observed connection. Second, constrained editing determines the support of the graph used by the rewired view. Third, differentiable gating and node-wise fusion determine how much the edited topology contributes to a prediction. This separation is important on heterophilic graphs because an edge can be structurally unusual without being uninformative, and an apparently useful candidate need not benefit every node to the same extent. Consequently, \acure\ does not treat curvature as a direct deletion rule or regard every proposed edge as equally reliable.

Let $G=(V,E,X)$ be an undirected simple graph with node set $V$, $m=|E|$ unique undirected edges, and node-feature matrix $X\in\mathbb{R}^{|V|\times F}$, whose row $x_u\in\mathbb{R}^{F}$ is the feature vector of node $u$. Given the class labels of a subset of nodes, the task is to predict the labels of the remaining nodes. An edge is denoted by the unordered pair $e=\{u,v\}$, and $\mathcal{N}(u)$ is the open neighborhood of node $u$. All curvature computation, partitioning, sampling, and topology constraints operate on unique undirected edges. Active edges are expanded into two symmetric directed arcs only when passed to a message-passing backbone. This convention makes the partition and edit budgets independent of storage orientation and guarantees that the two message-passing directions of an undirected edge receive the same role and weight. Self-loops are not included in the partition; they are handled by each backbone according to its native propagation rule after editing.

\subsection{Curvature--Homophily Joint Scoring}\label{sec:m-chjs}

The structural coordinate of the edge representation is a chord-free modification of AFRC-4. Building on Forman--Ricci curvature~\citep{forman2003bochner,sreejith2016forman}, the AFRC-4 operator of \citet{fesser2024mitigating} adds triangle and four-cycle contributions. \acure\ keeps the triangle term but replaces the all-four-cycle term with a chord-free count. For each original edge $e=\{u,v\}$, we define
\begin{equation}
c_e^{\mathrm{cf}}=4-d_u-d_v+3\tau_{uv}+2q_{uv}^{\mathrm{cf}},
\label{eq:afrc}
\end{equation}
where $d_u=|\mathcal{N}(u)|$ and $d_v=|\mathcal{N}(v)|$ are the endpoint degrees, $\tau_{uv}$ is the number of triangles containing $e$, and $q_{uv}^{\mathrm{cf}}$ is the number of four-cycles containing $e$ whose two diagonals are absent. The published AFRC-4 definition counts all incident four-cycles~\citep{fesser2024mitigating,tori2025effectiveness}, and the superscript ``cf'' marks our chord-free variant. It avoids counting a densely closed motif as an independent four-cycle.

On its own, this curvature provides a local structural description rather than a task-specific decision. Small curvature values characterize edges in sparse or bottleneck-like neighborhood configurations, whereas triangle and four-cycle contributions distinguish these configurations from edges embedded in locally redundant motifs. This information can locate regions where message flow is restricted, but it does not determine whether the endpoint representations are semantically compatible. Curvature alone could therefore suppress informative heterophilic connections or propose structurally plausible but semantically unrelated neighbors.

The initial semantic coordinate is a label-free feature-similarity proxy~\citep{chen2020iterative}, given by
\begin{equation}
h_e^{(0)}=
\frac{x_u^{\top}x_v}{\lVert x_u\rVert_2\lVert x_v\rVert_2+\varepsilon},
\label{eq:homo}
\end{equation}
with a small numerical constant $\varepsilon>0$. Curvature and semantic similarity may have different scales and heavy-tailed distributions, so each coordinate is converted independently to a rank-based Gaussian score. We denote the rank-Gaussian transform of $c_e^{\mathrm{cf}}$ by $\widetilde c_e$ and the transformed semantic coordinate at partition event $t$ by $\widetilde h_e^{(t)}$, where $t=0$ denotes the initial partition and $t=1,2$ the two refinement events of \cref{sec:m-iplr}. When the event index is immaterial, we write the latter simply as $\widetilde h_e$. Equal observations receive the same empirical mid-rank, and the resulting quantiles are mapped to standard-normal scores. This monotone transformation preserves ordering within each signal while preventing a few extreme curvature values from dominating the joint partition.

The semantic coordinate is likewise treated as evidence rather than as a hard homophily assumption. High feature similarity supports compatibility, whereas low similarity becomes actionable only together with structural evidence and the intended edit. We thus define two operation-specific priorities as
\begin{equation}
s_{\mathrm{B}}(e)=\alpha\widetilde c_e+(1-\alpha)\widetilde h_e,
\qquad
s_{\mathrm{D}}(e)=\alpha\widetilde c_e-(1-\alpha)\widetilde h_e,
\label{eq:joint-score}
\end{equation}
where $\alpha\in[0,1]$ balances structural and semantic evidence. The bridge priority $s_{\mathrm{B}}$ identifies low-curvature, low-similarity bridge regions from which new connections may be proposed, and the removal priority $s_{\mathrm{D}}$, whose subscript stands for deletion, ranks structurally redundant edges with weak semantic evidence for removal. The opposite signs of the semantic term reflect the different purposes of the two operations. Candidate generation starts around bottleneck-like low-curvature regions and seeks semantically compatible alternatives, whereas removal targets edges that combine high curvature with weak semantic similarity. As a result, addition and removal are not obtained by applying opposite thresholds to a single ordering.

\subsection{BIC-Adaptive Partitioning}\label{sec:m-bap}

To avoid imposing fixed score thresholds, \acure\ models the joint evidence $\zeta_e=(\widetilde c_e,\widetilde h_e)^{\top}$ with a full-covariance GMM. Following the standard finite-mixture formulation of \citet{bishop2006pattern}, the density of the joint evidence is expressed as
\begin{equation}
\psi(\zeta_e)=\sum_{k=1}^{K_{\mathrm{mix}}}\rho_k
\varphi_2(\zeta_e;\mu_k,\Sigma_k).
\label{eq:gmm}
\end{equation}
Here, $\psi(\zeta_e)$ is the fitted mixture density, $k$ indexes a component, $\rho_k\geq0$ is its mixing proportion with $\sum_{k=1}^{K_{\mathrm{mix}}}\rho_k=1$, $\mu_k\in\mathbb{R}^{2}$ is its mean, and $\Sigma_k\in\mathbb{R}^{2\times2}$ is its full covariance matrix. The notation $\varphi_2(\,\cdot\,;\mu_k,\Sigma_k)$ denotes the corresponding bivariate Gaussian density, and $K_{\mathrm{mix}}$ is the number of mixture components. The number of components is selected from $K_{\mathrm{mix}}\in\{2,3,4\}$ by minimizing the BIC introduced by \citet{schwarz1978estimating}, and the selected value is denoted by $K_{\mathrm{mix}}^{\star}$. Each fit uses full covariance, five initializations, and at most 500 expectation--maximization (EM) iterations, and a non-converged candidate is excluded.

The mixture is fitted in the two-dimensional evidence space instead of on a pre-collapsed scalar. Its full covariance can represent the dependence between curvature and semantic similarity without assuming that one linear ordering is appropriate for all roles. BIC penalizes model complexity and adapts the partition to the observed score geometry within a small, prespecified candidate set, so $K_{\mathrm{mix}}^{\star}$ can differ between runs.

The bridge component is the component whose center has the smallest $s_{\mathrm{B}}$, and the removal component is the remaining component with the largest $s_{\mathrm{D}}$. An edge receives a role only when its posterior probability for the corresponding component is at least $0.70$. Within these posterior-qualified sets, bridge edges are ranked by increasing $s_{\mathrm{B}}$ and removal edges by decreasing $s_{\mathrm{D}}$, and each set is capped at $20\%$ of $m$. Removal is additionally degree-safe, so that no node loses more than half of its original incident edges and every non-isolated node retains at least one neighbor. Bridge edges are not themselves removed; they identify the regions in which candidates are generated.

All other edges remain neutral and are left unchanged by the partition. The posterior threshold prevents uncertain assignments from triggering an edit, and the global caps bound the overall perturbation even when a fitted component is large. Degree-safe filtering is applied after removal candidates have been prioritized; any candidate that would violate an endpoint's local budget or degree floor is skipped. Skipped edges are treated as retained edges in the rewired view and in the gate. The realized edit set thus depends on both statistical edge evidence and graph feasibility.

\subsection{Constrained Candidate Generation}\label{sec:m-cand}

For a bridge edge $\{u,v\}$, the valid candidate domain contains cross-neighborhood pairs that are neither self-loops nor existing edges~\citep{topping2021understanding}, and it is defined as
\begin{equation}
\mathcal{P}(u,v)=
\bigl\{\{a,b\}:a\in\mathcal{N}(u)\!\setminus\!\{v\},
b\in\mathcal{N}(v)\!\setminus\!\{u\},a\neq b,
\{a,b\}\notin E\bigr\}.
\label{eq:candidate-pool}
\end{equation}
This construction treats the two sides of a bridge as local search regions. Connecting their neighboring nodes can create alternative short routes around a bottleneck without introducing arbitrary graph-wide edges. Existing edges are excluded before sampling, and unordered pairs are canonicalized so that reverse duplicates and repeated proposals do not consume the budget.

The implementation samples at most 500 distinct pairs from this valid domain without replacement and retains the $K_{\mathrm{cand}}=3$ candidates with the highest current semantic similarity for each bridge. Here, $K_{\mathrm{cand}}$ denotes the number of candidates retained per bridge after ranking. Duplicate proposals from different bridges are merged into a single addition set. This set is capped at $20\%$ of $m$ and is subject to a node-level allowance equal to half the original degree, with a minimum allowance of one candidate. These constraints keep the additions at each node proportional to its original degree and still allow at least one addition at every low-degree node. If $E_{\mathrm{A}}$ and $E_{\mathrm{D}}$ denote the accepted addition and removal sets, respectively, the active topology is given by
\begin{equation}
E_{\mathrm{R}}=(E\setminus E_{\mathrm{D}})\cup E_{\mathrm{A}}.
\label{eq:rewired-topology}
\end{equation}
Edges in $E_{\mathrm{D}}$ are absent from the rewired view but remain in the original view. The sampling generator is seeded at the run level, making candidate construction reproducible for a fixed split and seed. At refinement, the same procedure is repeated using the updated semantic signal. Candidate rankings may then change, but the validity rules and edit budgets remain fixed. The candidate domains are also used by the domain-matched random control of \cref{sec:e-ablation}, which matches the realized edit counts and draws its edits from the same domains.

\subsection{Differentiable Edge Gating}\label{sec:m-deg}

Topology editing determines which edges are active, whereas a differentiable gate determines their reliability. To parameterize active-edge reliability and the role-alignment objective, the gate is evaluated for every retained, added, and removal-role edge. For an edge $e=\{u,v\}$, let $r_e\in\mathbb{R}^{2F+7}$ denote the orientation-invariant representation formed by concatenating the endpoint mean, their absolute difference, and seven role descriptors: transformed curvature, transformed semantic similarity, bridge priority, bridge and removal posteriors, and addition and removal indicators. Added edges use the prospective Forman term $4-d_u-d_v$, with degrees measured on the unchanged original graph, together with their current semantic similarity, zero GMM posteriors, and the addition indicator. An MLP maps this representation to a residual gate logit, and the gate is computed as
\begin{equation}
g_e=\sigma\!\left(
\operatorname{logit}\!\left(
\gamma_{\operatorname{role}(e)}\right)+
\operatorname{MLP}_{\theta}(r_e)\right),
\label{eq:gate}
\end{equation}
where $\sigma$ is the logistic sigmoid, $\operatorname{logit}=\sigma^{-1}$ is its inverse, $\theta$ denotes the trainable MLP parameters, $\operatorname{role}(e)\in\{\mathrm{retained},\mathrm{added}, \mathrm{removal}\}$ is the inferred category of edge $e$, and $\gamma_{\operatorname{role}(e)}$ is the corresponding initial reliability prior. The retained, added, and removal-role priors are $0.95$, $0.65$, and $0.35$, respectively, and $g_e\in(0,1)$ is the raw learned gate. The final gate layer is initialized as a zero residual around these priors.

These priors specify an initial role ordering without fixing the learned weights, with retained edges beginning close to full reliability, added edges at an intermediate value, and removal-role edges at a lower value. Because the MLP learns a residual in logit space, it can revise this ordering when the endpoint representation and role evidence support a different decision. The endpoint mean and absolute difference make the gate invariant to edge orientation. For added edges, structural and semantic descriptors are transformed jointly with those of original edges before entering the gate, so that both edge types share a common numerical scale.

For retained edges, the raw gate probabilities are converted to positive relative weights so that the gate can suppress or emphasize individual connections without shrinking the scale of the entire adjacency. The method maps the retained-edge gates to logit space, centers them by their mean, applies a bounded hyperbolic-tangent transformation, exponentiates the result with temperature one, and normalizes by the mean over retained edges. The resulting retained-edge weights are positive and have mean one. Added edges use their raw sigmoid gates because their role is to introduce new, selectively weighted message paths. Removal-role gates are still evaluated for the alignment objective, but those edges never enter the rewired propagation operator. The same active edge weights are reused across propagation layers, and unit-weight self-loops are added only after edge removal where required by the selected backbone.

We refer to the weight supplied to the backbone, namely the mean-one relative weight of a retained edge or the raw gate $g_e$ of an added edge, as the effective reliability of that edge. \acure-GCN supplies the effective reliabilities as weighted adjacency coefficients to the normalized GCN operator of \citet{kipf2016semi}. \acure-GATv2 incorporates each positive weight as a multiplicative prior on the unnormalized dynamic attention of \citet{brody2021attentive}. \acure-FAGCN multiplies the signed, degree-normalized message coefficient of \citet{bo2021beyond} by the non-negative reliability weight. \acure-GraphSAGE turns the neighborhood mean of \citet{hamilton2017inductive} into a weighted mean and leaves the separate root transformation unchanged. All variants share topology editing and gate estimation and keep their native propagation rule.

For attention, adding the logarithm of the effective reliability before the neighborhood softmax is equivalent to multiplying the unnormalized attention coefficient by that reliability. The gate thus acts as a structural prior on the attention weights. In FAGCN, the non-negative gate modulates reliability while the native signed coefficient continues to control low- and high-frequency propagation.

\subsection{Iterative Pseudo-Label Refinement}\label{sec:m-iplr}

The feature proxy provides label-free initial evidence but cannot reflect class structure learned later in training. Following the general pseudo-label principle of \citet{lee2013pseudo}, and motivated by class-probability agreement as semantic evidence~\citep{lam2026head}, we update the semantic coordinate only when both endpoints are sufficiently confident. The first refinement takes place when the adaptive phase is activated (\cref{sec:m-loss}); at that point, the router is still inactive, and the class logits come from the original-graph view of the anchor model. At the second refinement, 150 epochs later, the router is active, and the node-wise fused logits are used. In both cases, a softmax converts these logits into class probability vectors for the agreement computation. For each original edge and each sampled candidate pair, predictive agreement is twice the inner product of the endpoint probability vectors minus one, placing the result in $[-1,1]$. Endpoint confidence is the smaller of the two maximum class probabilities. When this confidence is at most $0.75$, the semantic coordinate remains equal to its initial feature-similarity value. Above this threshold, the contribution of predictive agreement increases linearly and reaches full weight at confidence $1$; the interpolation weight is clipped to $[0,1]$. The updated semantic coordinate $h_e^{(t)}$ at refinement event $t$ is a confidence-dependent convex blend of predictive agreement and the initial feature signal. This continuous interpolation avoids replacing the semantic evidence with brittle hard pseudo-label equality early in training.

The first refinement uses the current probability vectors directly, and the second applies exponential averaging that assigns weight $0.70$ to the probabilities retained from the first event and weight $0.30$ to the current probabilities. Each event updates the semantic coordinate, re-fits the GMM, and reconstructs the addition and removal sets. The complete partition-and-edit procedure is repeated, including BIC selection, posterior filtering, candidate validation, and degree safeguards. Curvature remains anchored to the original graph and thus separates stable structural evidence from evolving task evidence. Validation and test labels never enter either refinement. When the anchor phase runs to its 100-epoch cap, the two refinements follow epochs 100 and 250.

\subsection{Node-Wise Three-View Fusion}\label{sec:m-fusion}

The selected backbone, with parameters shared across the two graph views, produces class-logit vectors $z_u^{\mathrm{O}}$ on the original graph and $z_u^{\mathrm{R}}$ on the gated rewired graph, each with one entry per class. A third vector, $z_u^{\mathrm{H}}$, is produced by a hop-separated expert with its own parameters. Following the separation of ego, one-hop, and two-hop information that has been shown to be effective under heterophily~\citep{abu2019mixhop,zhu2020beyond}, the expert keeps these contexts apart and does not learn a propagation rule. Let $M_{\mathrm O}$ and $M_{\mathrm R}$ denote parameter-free mean aggregation over the neighbors of a node in the original graph and in the rewired support $E_{\mathrm R}$, respectively, without self-loops and without gate weights. The expert input of node $u$ is given by the concatenation
\begin{equation}
\xi_u=\bigl[\,x_u,\;(M_{\mathrm O}X)_u,\;(M_{\mathrm O}^{2}X)_u,\;
(M_{\mathrm R}X)_u,\;(M_{\mathrm R}^{2}X)_u,\;\pi_u\bigr],
\label{eq:expert-input}
\end{equation}
where $\pi_u\in\mathbb{R}^{15}$ is a node-level curvature profile. For each node, five label-free statistics are collected: $\log(1+d_u)$ and the minimum, maximum, mean, and standard deviation of the curvature $c_e^{\mathrm{cf}}$ over its incident original edges. Each statistic is standardized over the nodes, and the profile concatenates the five statistics with their one- and two-hop means under $M_{\mathrm O}$. A two-layer MLP maps the expert input $\xi_u$ to the expert logits $z_u^{\mathrm{H}}$. The propagated feature blocks are recomputed whenever the rewired support changes, but the profile is computed only once.

A two-layer router takes as input the concatenation of the three logit vectors, the difference between rewired and original logits, normalized log-degree, added- and removed-edge incidence, and mean active edge weight. Its three outputs are converted into non-negative, node-specific convex weights for the original, rewired, and expert views. The expert weight is limited to $0.90$ for each node and is rescaled when necessary so that its graph-wide mean does not exceed $0.65$. The remaining mass is divided between the original and rewired views according to their router scores, and the rewired view is guaranteed a minimum weight of $0.01$. The final fused class-logit vector $z_u$ is obtained as
\begin{equation}
z_u=\omega_u^{\mathrm{O}}z_u^{\mathrm{O}}+
\omega_u^{\mathrm{R}}z_u^{\mathrm{R}}+
\omega_u^{\mathrm{H}}z_u^{\mathrm{H}},
\label{eq:three-view-fusion}
\end{equation}
where the router weights $\omega_u^{\mathrm{O}},\omega_u^{\mathrm{R}},\omega_u^{\mathrm{H}}\geq0$ sum to one. Applying the softmax function to $z_u$ yields the final class probabilities for node $u$. The bounding and renormalization procedure enforces the stated rewired-view floor and expert-view caps by construction. Consequently, the model can adapt the contribution of rewiring to local evidence without eliminating the proposed graph transformation.

Among the three views, the original view preserves the observed topology and anchors predictions against locally unhelpful edits. The rewired view carries messages through the topology and reliability weights learned by \acure. The expert view keeps a node's own features and its one- and two-hop contexts in separate input blocks instead of averaging them into a single representation. Its profile exposes degree and local curvature statistics that mean aggregation of node features cannot recover. Because the router input contains both the logit difference and local edit statistics, fusion can be conditioned on predictive disagreement and on the local magnitude of the intervention.

A positive rewired-view floor ensures that an adaptive checkpoint evaluates the proposed transformation. Per-node and graph-level expert caps prevent the fused prediction from reducing to the expert alone, and the original view remains available when local rewiring is less useful. When the adaptive phase begins, the router is initialized so that the original, rewired, and expert views receive weights of approximately $0.94$, $0.05$, and $0.01$. The fused model therefore starts from the anchor backbone and departs from it only as far as training supports.

\subsection{Objective and Optimization}\label{sec:m-loss}

The training objective, which combines supervised classification of the fused prediction with view-specific supervision, role alignment, router regularization, and cross-view consistency, is written as
\begin{equation}
\mathcal{L}=\mathcal{L}_{\mathrm{CE}}+
\mathcal{L}_{\mathrm{view}}+
\lambda_{\mathrm{align}}\mathcal{L}_{\mathrm{align}}+
\lambda_{\mathrm{route}}\mathcal{L}_{\mathrm{route}}+
\lambda_{\mathrm{cons}}\mathcal{L}_{\mathrm{cons}}.
\label{eq:loss}
\end{equation}
Here, $\mathcal{L}_{\mathrm{CE}}$ is the cross-entropy (CE) of the fused prediction over labeled training nodes, and $\mathcal{L}_{\mathrm{view}}$ is the sum of the CE losses of the original-view, rewired-view, and expert predictions over the same nodes, each with unit weight. This view-specific supervision keeps every view a valid predictor in its own right, so that a view that currently receives little router weight is still trained. $\mathcal{L}_{\mathrm{align}}$ is the gate-alignment loss, $\mathcal{L}_{\mathrm{route}}$ is the router regularizer, $\mathcal{L}_{\mathrm{cons}}$ is the consistency term, and $\lambda_{\mathrm{align}},\lambda_{\mathrm{route}},\lambda_{\mathrm{cons}}\geq0$ are their coefficients. If both role sets are non-empty, the alignment term is given by
\begin{equation}
\mathcal{L}_{\mathrm{align}}=
\max\!\left(0,\bar g_{\mathrm{D}}-\bar g_{\mathrm{A}}+\delta\right),
\label{eq:align}
\end{equation}
where $\bar g_{\mathrm{A}}$ and $\bar g_{\mathrm{D}}$ are the mean raw gates over the de-duplicated addition and removal-role sets, respectively, and $\delta\geq0$ is the alignment margin. The term encourages added edges to receive greater average reliability than edges marked for removal by at least this margin, without prescribing individual gate values; it is zero when either role set is empty. The router regularizer is a squared hinge penalty on the graph-wide mean expert weight before the hard mean cap is applied. This penalty becomes active only when the mean exceeds $0.60$ and discourages the routing from collapsing onto the expert view, although the final mixture is already constrained by construction. For the alignment and router terms, we use $\lambda_{\mathrm{align}}=0.10$, the margin $\delta=0.20$, and $\lambda_{\mathrm{route}}=0.50$.

The consistency term uses no labels and is the CE between a sharpened, gradient-detached copy of the fused class probabilities (softmax temperature $0.5$) and the predictions of the original and rewired views, averaged over all nodes and over the two views. Its coefficient $\lambda_{\mathrm{cons}}$ decreases with the label rate and equals 0.5 times one minus the ratio of training to non-training nodes; it is set to zero when this quantity is negative. The term is therefore active on the sparsely labeled Cora split and vanishes on the five heterophilic benchmarks, whose splits assign half of the nodes to training.

Training starts with an anchor phase in which the backbone is trained on the original view in the same way as its vanilla counterpart, while the expert is pre-trained in parallel with its own CE loss, and the two parameter sets are disjoint. The anchor phase ends when the validation metric has not improved for 30 epochs, and at the latest after 100 epochs. The parameters with the best anchor validation score are then restored, the optimizer moments are reset, and the gate, rewired view, expert view, and router are activated. Only checkpoints from this adaptive phase are eligible for selection. Each run lasts at least 100 and at most 500 epochs, with an early-stopping patience of 100 epochs. Checkpoint selection depends exclusively on validation performance; test metrics are evaluated only for the validation-selected checkpoint.

The anchor phase establishes a matched original-graph backbone before adaptive topology and routing are introduced, and the router initialization described in \cref{sec:m-fusion} makes the first adaptive model nearly identical to it. Two measures stabilize the transition from the anchor phase to the adaptive phase. First, a learning-rate warm-up increases the learning rate of every parameter group linearly from one tenth of its value to its full value over the first ten adaptive epochs. Without it, the first Adam steps after a moment reset would be large even for parameters that have already converged. Second, if the anchor phase ends before its 100-epoch cap, indicating that the backbone has already peaked on validation, the backbone learning rate is reduced by a factor of ten for the adaptive phase; otherwise, it retains the paired baseline learning rate.

\subsection{Computational Cost}

Recall that $m$ denotes the number of unique undirected edges. Local motif enumeration for the chord-free curvature is the dominant structural preprocessing step; its cost depends on the graph degree distribution and the number of short cycles. Curvature is computed once on the original graph and reused at both refinement events.

For a candidate model with $K_{\mathrm{mix}}$ components, the work of each EM iteration is proportional to $K_{\mathrm{mix}}m$ because the evidence dimension is fixed at two. Since $K_{\mathrm{mix}}\in\{2,3,4\}$, each fit uses at most 500 iterations, and the number of initializations is fixed, the complete BIC search is linear in $m$ up to fixed multiplicative constants. Candidate validation and ranking add work proportional to the number of valid candidate pairs examined during one partition update, and storage proportional to $m$ plus that number.

During training, gate evaluation is linear in the number of active edges. The two graph views share all backbone parameters but require separate forward passes. The expert view requires no message passing during training, because its propagated inputs are obtained with four sparse mean aggregations whenever the rewired support changes and its curvature profile is computed once. Thus, \acure\ adds the gate, the router, and one two-layer MLP to the backbone parameters, together with additional graph-processing and activation costs, without tripling the encoder parameter count.

\begin{algorithm}[!t]
\caption{Training procedure for \acure}
\label{alg:acure}
\begin{algorithmic}[1]
\Require $G=(V,E,X)$, labeled nodes, a GNN backbone
\State Compute $c_e^{\mathrm{cf}}$, $h_e^{(0)}$, and $\pi_u$
\State Select $K_{\mathrm{mix}}^\star$ by BIC and build $E_{\mathrm R}$ and $\xi_u$
\For{each epoch}
    \If{refinement epoch}
        \State Refine $\widetilde h_e$; redo BIC, $E_{\mathrm R}$, and $\xi_u$
    \EndIf
    \If{anchor phase}
        \State Fit the backbone on $E$ and the expert
    \Else
        \State Minimize $\mathcal L$ with gates $g_e$ and fusion $z_u$
    \EndIf
    \State Evaluate on the validation nodes
    \State Once the anchor phase stops, restore its best parameters and switch phase
    \State Stop if the patience rule is met
\EndFor
\State \Return the best eligible validation checkpoint
\end{algorithmic}
\end{algorithm}

\section{Experiments}\label{sec:experiments}

\subsection{Experimental Setup}\label{sec:e-setup}

\subsubsection{Datasets and evaluation metrics.}

We use the five heterophilic node-classification datasets introduced by \citet{platonov2023critical}: Roman-Empire, Amazon-Ratings, Minesweeper, Tolokers, and Questions. Cora~\citep{sen2008collective,yang2016revisiting} is included as a homophilic control on which neighboring nodes mostly share labels. \Cref{tab:datasets} summarizes their principal characteristics, including task type, graph size, and edge homophily. Collectively, the datasets span multi-class and binary tasks, with graph sizes ranging from 2,708 to 48,921 nodes and markedly different edge-homophily levels. The high edge homophily of Minesweeper, Tolokers, and Questions largely reflects class imbalance, because a single class covers 78--97\% of their nodes; their class-adjusted homophily~\citep{platonov2023critical} is only 0.01--0.09, compared with 0.77 for Cora. Following the benchmark protocol, we report test accuracy for Cora, Roman-Empire, and Amazon-Ratings, and area under the receiver operating characteristic curve (ROC-AUC) for Minesweeper, Tolokers, and Questions.

\begin{table}[t]
\caption{Dataset statistics. Edges are counted once per undirected pair; $\eta_{\mathrm{edge}}$ is the fraction of edges whose endpoints share a label.}
\label{tab:datasets}
\centering
\small
\setlength{\tabcolsep}{4pt}
\begin{tabular}{@{}lcrrrc@{}}
\toprule
\textbf{Dataset} & \textbf{Type} & \textbf{\#Nodes} &
\textbf{\#Edges} &
\textbf{\#Classes} & $\boldsymbol{\eta_{\mathrm{edge}}}$ \\
\midrule
Cora            & homophilic   &  2{,}708 &   5{,}278 &  7 & 0.81 \\
\midrule
Roman-Empire    & heterophilic & 22{,}662 &  32{,}927 & 18 & 0.05 \\
Amazon-Ratings  & heterophilic & 24{,}492 &  93{,}050 &  5 & 0.38 \\
Minesweeper     & heterophilic & 10{,}000 &  39{,}402 &  2 & 0.68 \\
Tolokers        & heterophilic & 11{,}758 & 519{,}000 &  2 & 0.59 \\
Questions       & heterophilic & 48{,}921 & 153{,}540 &  2 & 0.84 \\
\bottomrule
\end{tabular}
\end{table}

\subsubsection{Baselines.}
The comparison covers five families of baselines, ranging from standard backbones to heterophily-specific architectures. The first contains standard message-passing backbones: GCN~\citep{kipf2016semi}, GATv1~\citep{velivckovic2017graph}, GATv2~\citep{brody2021attentive}, GCNII~\citep{chen2020simple}, and GraphSAGE~\citep{hamilton2017inductive}. The second is a random-rewiring baseline (Random) that edits edges without structural or semantic guidance and is followed by the same GCN downstream model. The third comprises curvature-based graph-rewiring methods: BORF~\citep{nguyen2023revisiting}, SDRF~\citep{topping2021understanding}, and AFRC-4~\citep{fesser2024mitigating}. The fourth is IDGL~\citep{chen2020iterative}, a learnable-rewiring method that refines the graph jointly with node embeddings. The fifth contains architectures designed for heterophilic graphs: GPR-GNN~\citep{chien2020adaptive}, H$_2$GCN~\citep{zhu2020beyond}, and FAGCN~\citep{bo2021beyond}. We instantiate \acure\ with GCN, GATv2, FAGCN, and GraphSAGE to evaluate whether the rewiring framework transfers across distinct propagation operators. Comparisons between each \acure\ variant and its vanilla counterpart are matched in backbone size, optimization settings, data split, and seed; these paired comparisons are the primary evidence for the contribution of \acure.

All message-passing baselines are trained in our own pipeline with the same data splits, seeds, and validation-based checkpoint selection. GCN, GATv1, and GATv2 use the corresponding PyTorch Geometric layers, whereas GCNII, GraphSAGE, GPR-GNN, H$_2$GCN, and FAGCN are reimplemented from their published propagation rules. BORF, SDRF, AFRC-4, and IDGL are instead run from the authors' released implementations at fixed revisions, and each curvature method is followed by the same GCN downstream model. On Tolokers and Questions, the released BORF code exceeds the available memory, so its distance and transport-cost matrices are evaluated on demand without changing the selected edits. IDGL is used in its original form on Cora and in its anchor-based variant with 300 anchors on the five heterophilic datasets.

\subsubsection{Training protocol and reporting.}
For each heterophilic dataset, we evaluate the first five of the ten predefined splits with three training seeds per split, yielding 15 runs per method; Cora uses three seeds on its standard split. We report the mean and sample standard deviation of the test metric at the validation-selected checkpoint. Differences between methods are computed from unrounded means and rounded only for presentation. Training follows the epoch limits and patience rule of \cref{sec:m-loss}.

For paired inference, we average the three matched seeds within each split and treat the resulting five split means as the experimental units. We use two-sided paired $t$-tests and adjust the 20 resulting $p$-values with Holm's step-down procedure~\citep{holm1979simple}. Because Cora has only one predefined split, its results are descriptive. The component analysis of \cref{sec:e-ablation} instead pairs individual runs and applies Holm's procedure over its variants.

\subsubsection{Implementation details.}
The implementation is written in Python and uses PyTorch~\citep{paszke2019pytorch}, PyTorch Geometric~\citep{fey2019fast}, Numba~\citep{lam2015numba}, and \texttt{scikit-learn}~\citep{pedregosa2011scikit}. For the matched comparisons used to assess the effect of \acure, each vanilla and \acure\ variant uses the same backbone architecture and base optimization settings. The GCN, GATv2, FAGCN, and GraphSAGE variants use two layers, hidden dimension 256, dropout 0.5, and Adam~\citep{kingma2014adam} with learning rate $10^{-2}$ and weight decay $5\!\times\!10^{-4}$. FAGCN retains its native signed propagation rule, with its initial-residual coefficient set to 0.3, and GraphSAGE uses mean aggregation. The expert view is a two-layer MLP with hidden dimension 256 and dropout 0.5. GATv2 uses four attention heads, except on Tolokers, where both the vanilla and \acure\ variants use a prespecified two-head configuration to fit the available 24-GiB graphics processing unit memory.

For the main \acure\ experiments, we set the score weight $\alpha$ of \cref{eq:joint-score} to 0.5. All remaining \acure\ settings follow the fixed configuration specified in \Cref{sec:method}, except where an ablation or sensitivity experiment states otherwise. These settings were chosen on validation performance in preliminary runs and fixed before the final evaluation.

\subsection{Main Results}\label{sec:e-main}

\begin{table*}[t]
\caption{Test performance (\%) on the six benchmarks. Values are the mean $\pm$ sample standard deviation over 15 runs (five splits $\times$ three seeds) on the heterophilic datasets and over three seeds on Cora. Datasets marked with $^{\dagger}$ report ROC-AUC, and the others report accuracy. In each column, the best and second-best means are in bold and underlined, respectively.}
\label{tab:main}
\centering
\small
\setlength{\tabcolsep}{4pt}
\begin{tabular}{lcccccc}
\toprule
Method & Cora & Roman-Emp. & Amazon-Rat. & Minesweep.$^\dagger$
& Tolokers$^\dagger$ & Questions$^\dagger$ \\
\midrule
GCN & 81.00$\pm$1.00 & 51.33$\pm$0.33 & 44.00$\pm$0.49 & 72.63$\pm$0.88 & 76.17$\pm$1.28 & 70.89$\pm$1.21 \\
GATv1 & 79.60$\pm$1.31 & 55.61$\pm$2.03 & 44.70$\pm$0.59 & 88.27$\pm$0.79 & 78.91$\pm$1.04 & 72.49$\pm$0.41 \\
GATv2 & 78.67$\pm$0.81 & 70.04$\pm$1.62 & 45.18$\pm$0.51 & 88.72$\pm$1.27 & 81.47$\pm$0.59 & 70.89$\pm$0.91 \\
GCNII & \textbf{83.30$\pm$0.62} & 64.86$\pm$0.40 & 42.59$\pm$0.31 & 68.34$\pm$1.09 & 77.34$\pm$1.30 & 73.17$\pm$0.90 \\
GraphSAGE & 79.83$\pm$0.40 & 79.19$\pm$0.55 & 48.29$\pm$0.53 & 90.61$\pm$0.22 & 82.36$\pm$0.68 & 74.99$\pm$0.77 \\
\midrule
Random & 80.90$\pm$1.14 & 51.30$\pm$0.29 & 44.13$\pm$0.45 & 72.61$\pm$0.88 & 76.15$\pm$1.24 & 70.94$\pm$1.20 \\
\midrule
BORF & 81.80$\pm$0.60 & 51.32$\pm$0.33 & 44.20$\pm$0.62 & 72.62$\pm$0.90 & 76.21$\pm$1.25 & 70.85$\pm$1.20 \\
SDRF & 81.03$\pm$1.15 & 51.23$\pm$0.35 & 44.02$\pm$0.64 & 72.60$\pm$0.88 & 76.16$\pm$1.28 & 70.86$\pm$1.18 \\
AFRC-4 & 81.00$\pm$1.00 & 51.39$\pm$0.38 & 43.96$\pm$0.52 & 72.62$\pm$0.88 & 76.15$\pm$1.27 & 70.83$\pm$1.18 \\
\midrule
IDGL & \underline{82.30$\pm$0.36} & 51.63$\pm$0.74 & 49.41$\pm$0.55 & 73.01$\pm$1.19 & 74.59$\pm$1.55 & 68.72$\pm$1.74 \\
\midrule
GPR-GNN & 82.07$\pm$0.61 & 72.91$\pm$0.56 & 46.11$\pm$0.39 & 88.62$\pm$0.56 & 71.65$\pm$0.63 & 74.34$\pm$0.92 \\
H$_2$GCN & 81.53$\pm$0.81 & 81.83$\pm$0.45 & 47.30$\pm$0.54 & 90.43$\pm$0.16 & 81.26$\pm$1.02 & 76.68$\pm$0.95 \\
FAGCN & 78.50$\pm$3.30 & 64.90$\pm$0.56 & 42.37$\pm$0.41 & 86.39$\pm$1.06 & 77.78$\pm$1.48 & 74.39$\pm$2.02 \\
\midrule
\textbf{\acure-GCN}
& 81.43$\pm$0.51 & 82.39$\pm$0.32 & 51.52$\pm$0.32 & 90.09$\pm$0.14 & 84.62$\pm$0.86 & \underline{78.96$\pm$0.83} \\
\textbf{\acure-GATv2}
& 79.03$\pm$0.65 & \underline{82.49$\pm$0.41} & \underline{51.89$\pm$0.51} & \underline{90.88$\pm$0.36} & \textbf{84.88$\pm$0.71} & \textbf{79.09$\pm$0.70} \\
\textbf{\acure-FAGCN}
& 80.13$\pm$1.53 & 82.36$\pm$0.51 & 51.54$\pm$0.59 & 90.05$\pm$0.12 & 84.40$\pm$0.79 & 78.94$\pm$0.93 \\
\textbf{\acure-GraphSAGE}
& 81.53$\pm$0.85 & \textbf{82.96$\pm$0.45} & \textbf{51.93$\pm$0.42} & \textbf{91.57$\pm$0.26} & \underline{84.69$\pm$0.59} & 78.83$\pm$0.79 \\
\bottomrule
\end{tabular}
\end{table*}

\Cref{tab:main} reports the full comparison, and the results support three main observations. First, every \acure\ variant improves on its matched vanilla backbone on every heterophilic dataset. On Roman-Empire, \acure-GCN improves on GCN by 31.07 accuracy points ($82.39$ vs. $51.33$). \acure-GATv2, \acure-FAGCN, and \acure-GraphSAGE improve on their backbones by 12.46, 17.46, and 3.77 points, respectively. Across the four backbones, the gains range from 3.64 to 9.17 accuracy points on Amazon-Ratings, and from 0.97 to 17.47, 2.33 to 8.46, and 3.84 to 8.20 ROC-AUC points on Minesweeper, Tolokers, and Questions, respectively. On every heterophilic dataset, the gains are largest for the weakest backbones and smallest for the strongest one, GraphSAGE. As a result, the four \acure\ variants lie within 0.60 points of one another on Roman-Empire, Amazon-Ratings, Tolokers, and Questions, although their backbones differ by up to 27.87 points. The framework is therefore not tied to a single backbone operator, and the performance it reaches appears to depend more on its added components than on the starting backbone.

Second, the \acure\ variants obtain the highest and second-highest means on all five heterophilic datasets. \acure-GraphSAGE leads on Roman-Empire ($82.96\pm0.45$), Amazon-Ratings ($51.93\pm0.42$), and Minesweeper ($91.57\pm0.26$), and \acure-GATv2 leads on Tolokers ($84.88\pm0.71$) and Questions ($79.09\pm0.70$). The strongest competing method is H$_2$GCN on Roman-Empire and Questions, IDGL on Amazon-Ratings, and GraphSAGE on Minesweeper and Tolokers. The best \acure\ variant exceeds it by 1.13 points on Roman-Empire, 2.51 on Amazon-Ratings, 0.97 on Minesweeper, 2.52 on Tolokers, and 2.42 on Questions. On Roman-Empire, Amazon-Ratings, Tolokers, and Questions, all four \acure\ variants exceed every other evaluated method; on Minesweeper, \acure-GCN and \acure-FAGCN remain below GraphSAGE and H$_2$GCN.

Third, because BORF, SDRF, AFRC-4, and \acure-GCN share a GCN downstream backbone, this group provides the most direct comparison of rewiring rules. The three curvature baselines remain within 0.80 points of vanilla GCN on every dataset. By contrast, \acure-GCN exceeds the strongest of them by 31.01 points on Roman-Empire, 7.33 on Amazon-Ratings, 17.47 on Minesweeper, 8.41 on Tolokers, and 8.10 on Questions. Topology-only curvature rewiring therefore does not account for the observed gains. The learnable-rewiring baseline IDGL improves on vanilla GCN by more than five points on Amazon-Ratings but falls below it on Tolokers and Questions. Every \acure\ variant exceeds IDGL on all five heterophilic datasets.

The Cora control shows how \acure\ behaves on a homophilic graph. On this graph, the four \acure\ variants have higher means than their matched vanilla backbones, by 0.43, 0.37, 1.63, and 1.70 points for GCN, GATv2, FAGCN, and GraphSAGE, respectively. These differences rest on three runs of a single split and are therefore descriptive; the best Cora result is obtained by GCNII. The margins are smaller than in most heterophilic comparisons and are consistent with the intended use of \acure, whose adaptive views are most useful when the original neighborhoods are not already aligned with the task.

\subsection{Expert-View Design}\label{sec:e-controls}

The component analysis in \cref{sec:e-ablation} identifies the expert view as the largest contributor on Roman-Empire, with an 18.92-point loss when it is removed. \Cref{tab:expert-design} examines how its design affects performance. With the rest of the model, the splits, and the seeds unchanged, the hop-separated expert of \cref{sec:m-fusion} is replaced by five alternatives. The first is a shared-backbone ego view that applies the backbone to each node without edges, the second is an MLP without neighborhood context, and the third is an MLP on the hop blocks averaged into one. The fourth is an MLP on personalized PageRank (PPR) diffusions of the features (teleport probability 0.1, ten steps), and the fifth is a separate two-layer GCN on the original graph. Except for the shared ego view, every alternative receives the curvature profile, so the comparison isolates how neighborhood information enters the expert. The comparison uses the three heterophilic graphs with the fewest edges (Roman-Empire, Amazon-Ratings, and Minesweeper) and the simplest and the strongest of the four backbones (GCN and GraphSAGE, respectively). Alongside the benchmark metric, accuracy (Acc) or ROC-AUC (AUC), it reports further metrics: macro-F1 (F1) weights the 18 Roman-Empire and five Amazon-Ratings classes equally, average precision (AP) focuses on the rare positive class of Minesweeper, and the negative log-likelihood (NLL) evaluates the predicted probabilities.

\begin{table*}[t]
\caption{Expert-view design. In each block, the first row is the full model, and the other rows give the change (alternative minus full model) when its hop-separated expert is replaced. Acc, F1, AUC, and AP are in percent, and lower NLL is better.}
\label{tab:expert-design}
\centering
\small
\setlength{\tabcolsep}{0pt}
\begin{tabular*}{\textwidth}{@{\extracolsep{\fill}}lccccccccc@{\hspace{4pt}}}
\toprule
 & \multicolumn{3}{c}{Roman-Empire} & \multicolumn{3}{c}{Amazon-Ratings} & \multicolumn{3}{c}{Minesweeper} \\
\cmidrule(lr){2-4}\cmidrule(lr){5-7}\cmidrule(l){8-10}
Expert view & Acc & F1 & NLL & Acc & F1 & NLL & AUC & AP & NLL \\
\midrule
\multicolumn{10}{@{}l}{\emph{\acure-GCN}} \\
\quad Full model (hop-separated) & $82.39$ & $77.06$ & $0.556$ & $51.52$ & $42.40$ & $1.236$ & $90.09$ & $68.03$ & $0.301$ \\
\quad Shared-backbone ego view & $-9.54$ & $-12.53$ & $+0.312$ & $-4.03$ & $-8.13$ & $+0.024$ & $-8.20$ & $-15.10$ & $+0.089$ \\
\quad No neighborhood context & $-4.41$ & $-6.14$ & $+0.120$ & $-2.96$ & $-6.71$ & $+0.026$ & $-7.01$ & $-12.95$ & $+0.082$ \\
\quad Averaged hop features & $-8.32$ & $-10.54$ & $+0.257$ & $-3.57$ & $-8.68$ & $+0.001$ & $-7.64$ & $-14.36$ & $+0.084$ \\
\quad PPR diffusion features & $-3.33$ & $-4.17$ & $+0.087$ & $-1.05$ & $-1.96$ & $-0.002$ & $-7.65$ & $-15.48$ & $+0.087$ \\
\quad Separate GCN expert & $-15.81$ & $-18.69$ & $+0.494$ & $-4.15$ & $-9.29$ & $+0.019$ & $-8.10$ & $-14.87$ & $+0.088$ \\
\midrule
\multicolumn{10}{@{}l}{\emph{\acure-GraphSAGE}} \\
\quad Full model (hop-separated) & $82.96$ & $78.06$ & $0.527$ & $51.93$ & $42.94$ & $1.257$ & $91.57$ & $72.92$ & $0.280$ \\
\quad Shared-backbone ego view & $-3.05$ & $-3.82$ & $+0.111$ & $-0.63$ & $-0.44$ & $+0.037$ & $+0.06$ & $+0.38$ & $-0.001$ \\
\quad No neighborhood context & $-1.97$ & $-2.24$ & $+0.076$ & $-0.47$ & $-0.08$ & $+0.029$ & $-0.09$ & $-0.01$ & $+0.001$ \\
\quad Averaged hop features & $-2.45$ & $-2.90$ & $+0.090$ & $-0.42$ & $-0.01$ & $+0.038$ & $0.00$ & $+0.16$ & $0.000$ \\
\quad PPR diffusion features & $-1.59$ & $-1.94$ & $+0.051$ & $-0.17$ & $+0.33$ & $+0.025$ & $-0.10$ & $-0.11$ & $+0.001$ \\
\quad Separate GCN expert & $-3.06$ & $-3.86$ & $+0.110$ & $-0.37$ & $+0.05$ & $+0.038$ & $-0.09$ & $-0.08$ & $+0.001$ \\
\bottomrule
\end{tabular*}
\end{table*}

The full model has the better mean in 81 of the 90 comparisons of \Cref{tab:expert-design}. In the other nine, the alternative ties or leads by at most 0.38 points, or by at most 0.002 in NLL. With GCN, the alternatives lose 3.33 to 15.81 accuracy and 4.17 to 18.69 macro-F1 points on Roman-Empire, 1.05 to 4.15 accuracy and 1.96 to 9.29 macro-F1 points on Amazon-Ratings, and 7.01 to 8.20 ROC-AUC and 12.95 to 15.48 AP points on Minesweeper. With GraphSAGE on Roman-Empire, they lose 1.59 to 3.06 accuracy and 1.94 to 3.86 macro-F1 points. In these comparisons, the losses are larger in macro-F1 and AP than in accuracy and ROC-AUC, suggesting that the alternatives lose most on the smaller classes. Their NLL is also higher, except for the PPR expert with GCN on Amazon-Ratings, where it is lower by 0.002. Relative to the shared-backbone ego view, the hop-separated expert gains 9.54 and 4.03 accuracy points on Roman-Empire and Amazon-Ratings and 8.20 ROC-AUC points on Minesweeper with GCN. With GraphSAGE on Amazon-Ratings, the alternatives lose only 0.17 to 0.63 accuracy points, and their macro-F1 differs by at most 0.44 points, although their NLL is higher by 0.025 to 0.038. With GraphSAGE on Minesweeper, no alternative differs from the full model by more than 0.10 ROC-AUC or 0.38 AP points, and the shared ego view has a slightly higher AP than the full model. This smaller effect is consistent with the update rule of GraphSAGE, because this backbone already keeps a node's own representation separate from the mean of its neighbors and therefore gains less from the separation added by the expert.

\subsection{Paired Stability Analysis}\label{sec:e-stability}

Returning to the backbone comparison, \Cref{tab:stability} reports the paired split-level gains of the four \acure\ variants on the five heterophilic datasets, and all 20 gains remain significant after Holm adjustment. The improvements are largest for the weaker backbones, with GCN gaining between $+7.52$ points on Amazon-Ratings and $+31.07$ on Roman-Empire. They are smallest for GraphSAGE, the strongest of the four vanilla backbones on every heterophilic dataset, yet GraphSAGE still gains between $+0.97$ ROC-AUC points on Minesweeper and $+3.84$ on Questions. The \acure\ variants are also more stable where their backbones vary most, with the run-level standard deviation in \Cref{tab:main} falling from 1.62 to 0.41 for GATv2 on Roman-Empire, from 0.88 to 0.14 for GCN on Minesweeper, and from 2.02 to 0.93 for FAGCN on Questions. Because Cora has a single predefined split, it is not part of this analysis.

\begin{table}[t]
\caption{Gains of \acure\ over its vanilla backbone in \Cref{tab:main}. $^{\dagger}$ROC-AUC points; accuracy points otherwise. $^{*}$Holm-adjusted $p<0.05$.}
\label{tab:stability}
\centering
\small
\setlength{\tabcolsep}{5pt}
\begin{tabular}{@{}lcccc@{}}
\toprule
Dataset & GCN & GATv2 & FAGCN & GraphSAGE \\
\midrule
Roman-Empire & $+31.07$\rlap{$^{*}$} & $+12.46$\rlap{$^{*}$} & $+17.46$\rlap{$^{*}$} & $+3.77$\rlap{$^{*}$} \\
Amazon-Ratings & $+7.52$\rlap{$^{*}$} & $+6.70$\rlap{$^{*}$} & $+9.17$\rlap{$^{*}$} & $+3.64$\rlap{$^{*}$} \\
Minesweeper$^\dagger$ & $+17.47$\rlap{$^{*}$} & $+2.16$\rlap{$^{*}$} & $+3.66$\rlap{$^{*}$} & $+0.97$\rlap{$^{*}$} \\
Tolokers$^\dagger$ & $+8.46$\rlap{$^{*}$} & $+3.41$\rlap{$^{*}$} & $+6.62$\rlap{$^{*}$} & $+2.33$\rlap{$^{*}$} \\
Questions$^\dagger$ & $+8.07$\rlap{$^{*}$} & $+8.20$\rlap{$^{*}$} & $+4.56$\rlap{$^{*}$} & $+3.84$\rlap{$^{*}$} \\
\bottomrule
\end{tabular}
\end{table}

\subsection{Training Dynamics and Representation Smoothing}\label{sec:e-dynamics}

\begin{figure}[t]
\centering
\includegraphics[width=\linewidth]{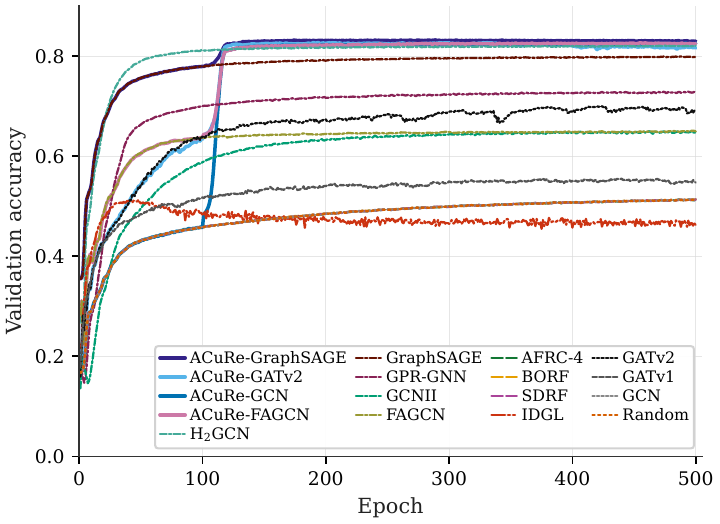}
\caption{Validation accuracy on Roman-Empire.}
\label{fig:learning}
\end{figure}

\Cref{fig:learning} shows validation accuracy on Roman-Empire over 500 training epochs. Vanilla GCN, Random, the three curvature baselines, and IDGL remain in the lowest performance regime. During the anchor phase, each \acure\ curve follows that of its backbone; once the adaptive phase is activated, all four \acure\ variants move to a common plateau at or above the level of every other method and remain stable thereafter. H$_2$GCN and GraphSAGE are the strongest competing methods on this dataset, and GPR-GNN and GATv2 occupy intermediate regimes. IDGL peaks at 0.51 near epoch 50 and then declines to 0.46, although its training loss continues to fall. These curves are consistent with the view that the adaptive views and router contribute beyond the anchor backbone.

To assess representation smoothing on a common graph, we follow asymptotic analyses of over-smoothing~\citep{oono2019graph} and the use of Dirichlet energy as a node-similarity measure~\citep{rusch2023survey}. At each training epoch, the class logits of each node are converted into a class-probability vector using the softmax function. For every unique, non-self, undirected edge in the original input graph, we compute the squared Euclidean distance between the probability vectors of its two endpoints and then average these distances over all original edges. We refer to this quantity as the probability Dirichlet energy. Lower values indicate that originally adjacent nodes have more similar predicted class distributions and hence exhibit stronger prediction smoothing.

This measure is a descriptive diagnostic and plays no role in training. Every method is evaluated using the same original edge set, so changes in graph density or method-specific rewiring do not alter the edges or the normalization.

\begin{figure}[t]
\centering
\includegraphics[width=\linewidth]{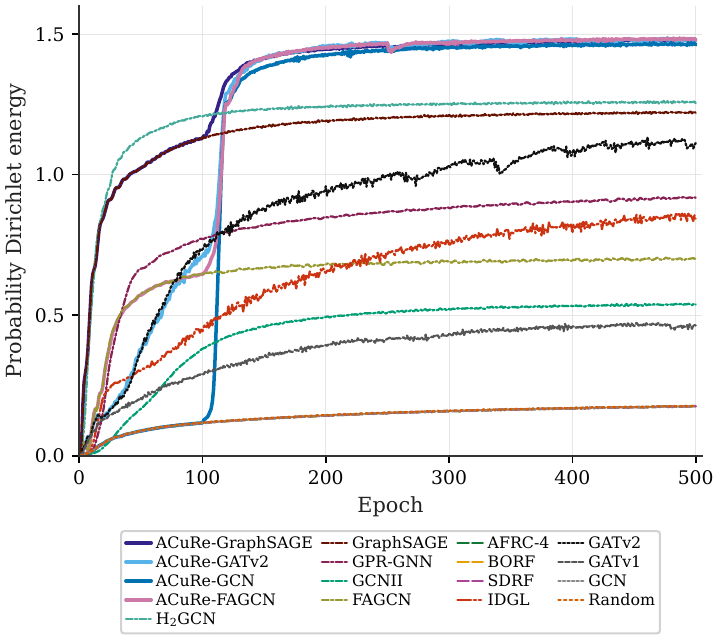}
\caption{Probability Dirichlet energy on Roman-Empire.}
\label{fig:dirichlet}
\end{figure}

On a graph as heterophilic as Roman-Empire, correct predictions differ across most edges, so a well-fitted classifier is expected to have high energy. For one-hot ground-truth labels, the energy equals $2(1-\eta_{\mathrm{edge}})$, where $\eta_{\mathrm{edge}}$ is the edge homophily of \Cref{tab:datasets}; this reference value is 1.91 on Roman-Empire (unrounded $\eta_{\mathrm{edge}}=0.047$). In \Cref{fig:dirichlet}, vanilla GCN, Random, and the three curvature baselines plateau at 0.18 (9\% of the label energy). The four \acure\ variants follow their backbones during the anchor phase and rise to 1.46--1.48 (77--78\%) after the adaptive phase is activated, above H$_2$GCN (1.25) and GraphSAGE (1.22). IDGL rises steadily to 0.84 while its validation accuracy declines. The ordering is consistent with better preservation of class-relevant variation on Roman-Empire.

\subsection{Component Analysis}\label{sec:e-ablation}

\Cref{tab:ablation} removes or replaces components of \acure-GCN on Roman-Empire. The expert view is the largest contributor, since the two graph views alone reach $63.47\%$, 18.92 points below the full model. These two views still exceed vanilla GCN ($51.33\%$) by 12.14 points. When rewiring is also disabled (no edge edits, gating, or refinement), accuracy falls to $51.72\%$, only 0.39 points above vanilla GCN, so this gain comes from the rewired view. Within the expert view, the curvature profile accounts for a substantial part of its contribution. Removing the profile costs 3.81 points, replacing it with its degree statistic alone costs 1.44 points, and computing it from curvature values permuted across edges costs 1.66 points. On this graph, curvature contributes information beyond node degree, but only when it is attached to the correct edges. View-specific supervision is the other component with a clear effect ($-0.60$ points).

Among the topology-construction variants in \Cref{tab:ablation}, only budget-matched random edits reduce accuracy significantly ($-0.44$ points). Random edits drawn from the \acure\ edit domains, removing the curvature term ($\alpha=0$), and disabling the gate change the mean by at most 0.12 points. On Roman-Empire, the improvement of \acure-GCN over GCN is thus attributable primarily to the curvature-profiled expert view. Since this ablation covers a single graph and backbone, the contribution of each component may differ in other settings.

\begin{table}[t]
\caption{Component analysis of \acure-GCN on Roman-Empire (test accuracy, \%). $\Delta$ is the variant minus the full model; Holm-$p$ is adjusted over the 11 variants listed.}
\label{tab:ablation}
\centering
\small
\setlength{\tabcolsep}{4pt}
\renewcommand{\arraystretch}{1.08}
\resizebox{\columnwidth}{!}{%
\begin{tabular}{@{}lccc@{}}
\toprule
Variant & Test accuracy (\%) & $\Delta$ & Holm-$p$ \\
\midrule
\textbf{Full \acure-GCN}
    & \textbf{82.39 $\pm$ 0.32} & -- & -- \\
\midrule
\multicolumn{4}{@{}l}{\emph{Expert view}} \\
\quad w/o expert view
    & 63.47 $\pm$ 0.54 & $-18.92$ & $4.2{\times}10^{-22}$ \\
\quad w/o expert view and rewiring
    & 51.72 $\pm$ 0.30 & $-30.68$ & $2.5{\times}10^{-28}$ \\
\quad w/o curvature profile
    & 78.58 $\pm$ 0.51 & $-3.81$ & $1.6{\times}10^{-14}$ \\
\quad degree-only profile
    & 80.96 $\pm$ 0.35 & $-1.44$ & $1.8{\times}10^{-10}$ \\
\quad permuted-curvature profile
    & 80.74 $\pm$ 0.45 & $-1.66$ & $1.7{\times}10^{-10}$ \\
\midrule
\multicolumn{4}{@{}l}{\emph{Fusion and training}} \\
\quad w/o view-specific supervision
    & 81.79 $\pm$ 0.43 & $-0.60$ & $1.3{\times}10^{-5}$ \\
\quad w/o learning-rate warm-up
    & 82.31 $\pm$ 0.41 & $-0.08$ & 0.670 \\
\midrule
\multicolumn{4}{@{}l}{\emph{Topology construction}} \\
\quad random edits, matched budget
    & 81.95 $\pm$ 0.48 & $-0.44$ & 0.012 \\
\quad random edits, matched candidate domain
    & 82.28 $\pm$ 0.40 & $-0.12$ & 0.610 \\
\quad w/o curvature term ($\alpha=0$)
    & 82.33 $\pm$ 0.45 & $-0.06$ & 0.670 \\
\quad w/o learnable gating
    & 82.28 $\pm$ 0.48 & $-0.12$ & 0.610 \\
\bottomrule
\end{tabular}%
}
\end{table}

\subsection{Sensitivity Analysis}\label{sec:e-sens}

\begin{figure}[t]
\centering
\includegraphics[width=0.49\linewidth]{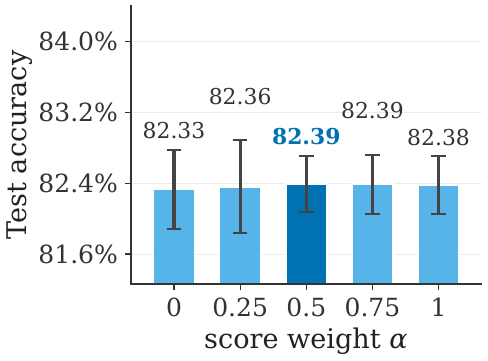}\hfill
\includegraphics[width=0.49\linewidth]{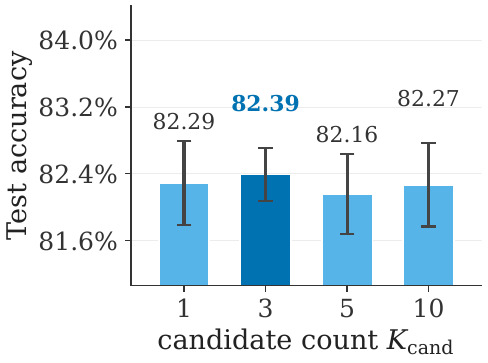}
\caption{Sensitivity of \acure-GCN on Roman-Empire (mean $\pm$ standard deviation over 15 runs) to $\alpha$ (left) and $K_{\mathrm{cand}}$ (right).}
\label{fig:sensitivity}
\end{figure}

We vary the score weight $\alpha\in\{0,0.25,0.5,0.75,1\}$ and candidate count $K_{\mathrm{cand}}\in\{1,3,5,10\}$ on Roman-Empire and evaluate each setting with the full 15-run protocol. Across the $\alpha$ sweep, the best and worst means differ by 0.06 accuracy points; across the candidate-count sweep, the range is 0.24 points. The default setting ($\alpha=0.5$, $K_{\mathrm{cand}}=3$) was fixed before these experiments, so \Cref{fig:sensitivity} indicates local robustness around this setting.

\subsection{Aggregate BIC Analysis}\label{sec:e-bic}

\Cref{tab:bic-aggregate} complements the representative BIC curves of \Cref{fig:partition,fig:partition-dense} with all 15 runs of the Roman-Empire and Minesweeper diagnostics. The initial partition selects three components in every Roman-Empire run and four in every Minesweeper run. Across the partition events of each dataset--backbone pair (the initial fit plus up to two refinements), Roman-Empire can change mixture complexity as the semantic evidence evolves, but Minesweeper remains at four components. The BIC gap measures how clearly the initial selection is preferred over the next-best converged candidate, and its magnitude is meaningful only within a dataset because BIC scales with sample size.

The BIC-selected setting (Auto-BIC) is competitive with the three fixed choices of $K_{\mathrm{mix}}$ but is not uniformly the highest-mean setting. For example, fixed $K_{\mathrm{mix}}=2$ has a higher mean than Auto-BIC for \acure-GCN on Minesweeper ($90.28$ vs. $90.09$), but Auto-BIC exceeds fixed $K_{\mathrm{mix}}=2$ by 0.41 points for \acure-GATv2 on the same dataset. All other differences between Auto-BIC and the fixed choices are at most 0.19 points. Across the four dataset--backbone pairs, Auto-BIC stays within the performance range of the fixed choices. BIC thus adapts the partition without validation or test metrics, although $K_{\mathrm{mix}}^\star$ need not maximize downstream test accuracy.

\begin{table*}[t]
\caption{BIC selections and test performance (\%) with fixed $K_{\mathrm{mix}}$ over 15 runs. All-event counts cover 45 partition events (43 for \acure-GCN on Minesweeper, where two runs stopped before the second refinement). The BIC gap is the mean initial BIC difference between the runner-up and the selected model. $^{\ddagger}$Same runs as Auto-BIC, since BIC selects four components at every event.}
\label{tab:bic-aggregate}
\centering
\scriptsize
\setlength{\tabcolsep}{3.5pt}
\resizebox{\textwidth}{!}{%
\begin{tabular}{llccccccc}
\toprule
Dataset & Backbone & Initial $K_{\mathrm{mix}}^\star$
& $K_{\mathrm{mix}}^\star$ over all events
& BIC gap & \multicolumn{4}{c}{Test performance (\%)} \\
\cmidrule(lr){6-9}
&&&&& Auto-BIC & Fixed 2 & Fixed 3 & Fixed 4 \\
\midrule
Roman-Emp. & GCN
& 3: 15/15 & 2: 2; 3: 42; 4: 1 & 65.39
& 82.39 $\pm$ 0.32 & 82.29 $\pm$ 0.40 & 82.34 $\pm$ 0.31 & 82.22 $\pm$ 0.37 \\
Roman-Emp. & GATv2
& 3: 15/15 & 2: 2; 3: 20; 4: 23 & 65.39
& 82.49 $\pm$ 0.41 & 82.30 $\pm$ 0.39 & 82.50 $\pm$ 0.45 & 82.45 $\pm$ 0.38 \\
Minesweep. & GCN
& 4: 15/15 & 4: 43 & $5.18\!\times\!10^4$
& 90.09 $\pm$ 0.14 & 90.28 $\pm$ 0.20 & 90.00 $\pm$ 0.14 & 90.09 $\pm$ 0.14$^{\ddagger}$ \\
Minesweep. & GATv2
& 4: 15/15 & 4: 45 & $5.18\!\times\!10^4$
& 90.88 $\pm$ 0.36 & 90.47 $\pm$ 0.23 & 90.90 $\pm$ 0.35 & 90.88 $\pm$ 0.36$^{\ddagger}$ \\
\bottomrule
\end{tabular}
}
\end{table*}

\subsection{Partition and Gate Diagnostics}\label{sec:e-partition}

\begin{figure*}[t]
\centering
\begin{minipage}[t]{0.49\linewidth}
\centering
\textbf{Roman-Empire: \acure-GATv2}\\[2mm]
\begin{minipage}[t]{0.48\linewidth}
\centering
\includegraphics[width=\linewidth]{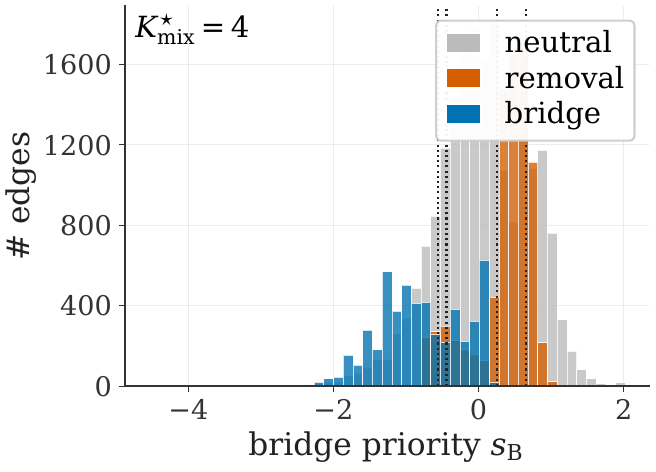}\\[-1mm]
\scriptsize (a) Bridge priority, $K_{\mathrm{mix}}^{\star}=4$
\end{minipage}\hfill
\begin{minipage}[t]{0.48\linewidth}
\centering
\includegraphics[width=\linewidth]{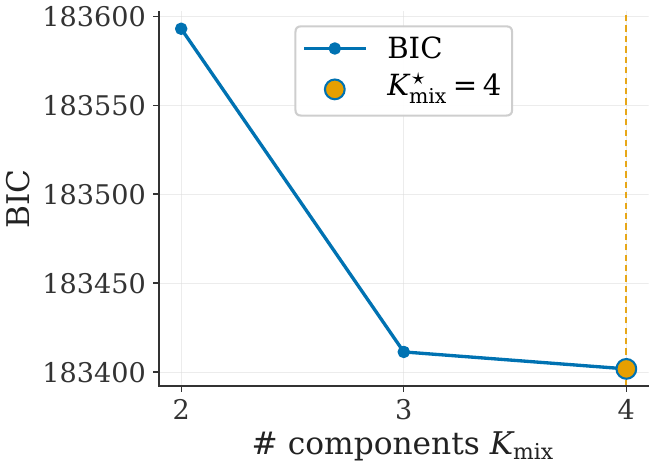}\\[-1mm]
\scriptsize (b) BIC model selection
\end{minipage}
\vspace{2mm}
\begin{minipage}[t]{0.48\linewidth}
\centering
\includegraphics[width=\linewidth]{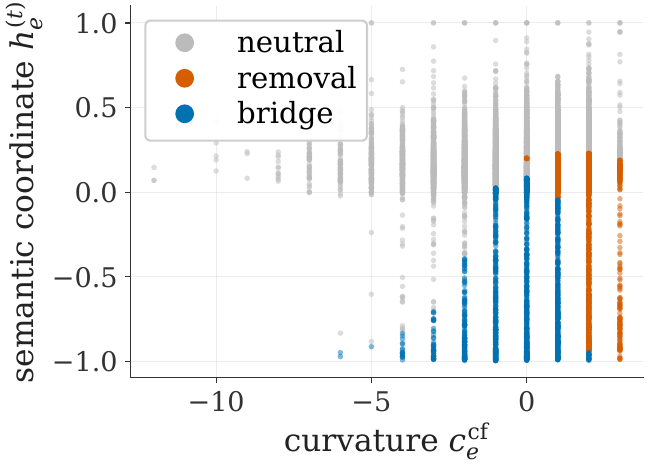}\\[-1mm]
\scriptsize (c) Curvature versus semantic coordinate
\end{minipage}\hfill
\begin{minipage}[t]{0.48\linewidth}
\centering
\includegraphics[width=\linewidth]{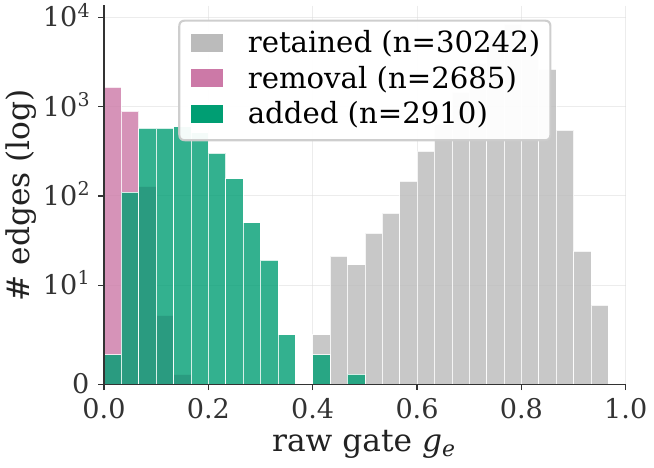}\\[-1mm]
\scriptsize (d) Learned gates by edit status
\end{minipage}
\end{minipage}\hfill
\begin{minipage}[t]{0.49\linewidth}
\centering
\textbf{Roman-Empire: \acure-GCN}\\[2mm]
\begin{minipage}[t]{0.48\linewidth}
\centering
\includegraphics[width=\linewidth]{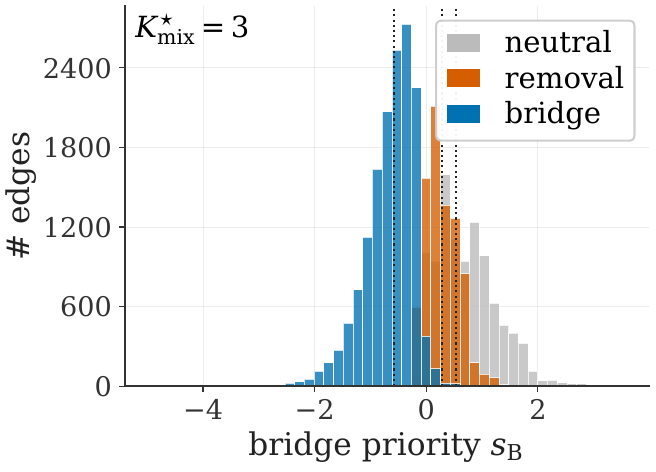}\\[-1mm]
\scriptsize (a) Bridge priority, $K_{\mathrm{mix}}^{\star}=3$
\end{minipage}\hfill
\begin{minipage}[t]{0.48\linewidth}
\centering
\includegraphics[width=\linewidth]{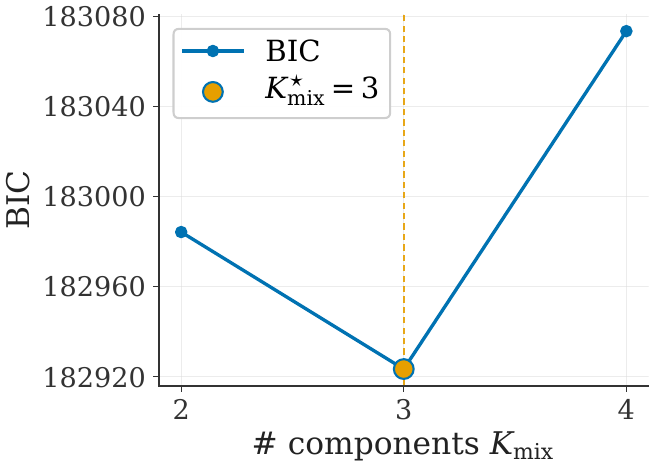}\\[-1mm]
\scriptsize (b) BIC model selection
\end{minipage}
\vspace{2mm}
\begin{minipage}[t]{0.48\linewidth}
\centering
\includegraphics[width=\linewidth]{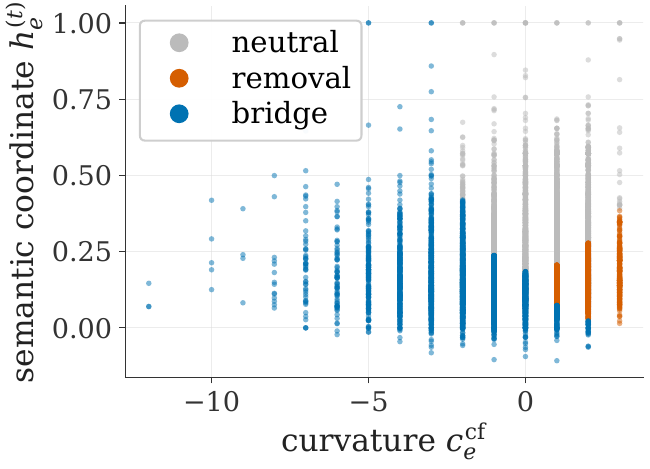}\\[-1mm]
\scriptsize (c) Curvature versus semantic coordinate
\end{minipage}\hfill
\begin{minipage}[t]{0.48\linewidth}
\centering
\includegraphics[width=\linewidth]{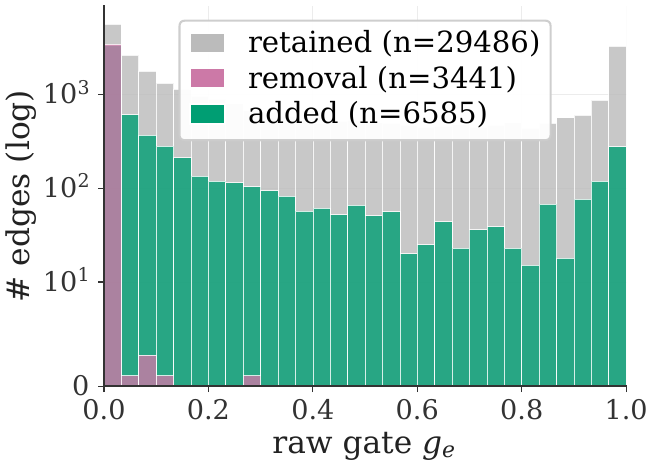}\\[-1mm]
\scriptsize (d) Learned gates by edit status
\end{minipage}
\end{minipage}
\caption{Partition diagnostics of \acure-GATv2 and \acure-GCN on Roman-Empire (split 0, seed 0, $t=2$). Dotted lines in (a) mark the bridge priority $s_{\mathrm{B}}$ of the $K_{\mathrm{mix}}^{\star}$ component means $\mu_k$.}
\label{fig:partition}
\end{figure*}

\begin{figure*}[t]
\centering
\begin{minipage}[t]{0.49\linewidth}
\centering
\textbf{Tolokers: \acure-GATv2}\\[2mm]
\begin{minipage}[t]{0.48\linewidth}
\centering
\includegraphics[width=\linewidth]{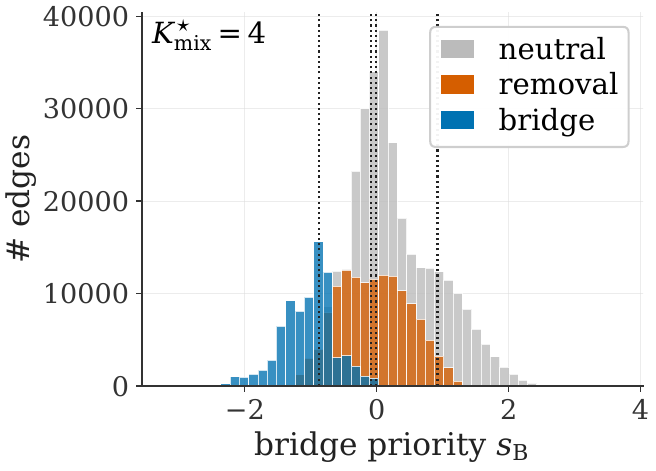}\\[-1mm]
\scriptsize (a) Bridge priority, $K_{\mathrm{mix}}^{\star}=4$
\end{minipage}\hfill
\begin{minipage}[t]{0.48\linewidth}
\centering
\includegraphics[width=\linewidth]{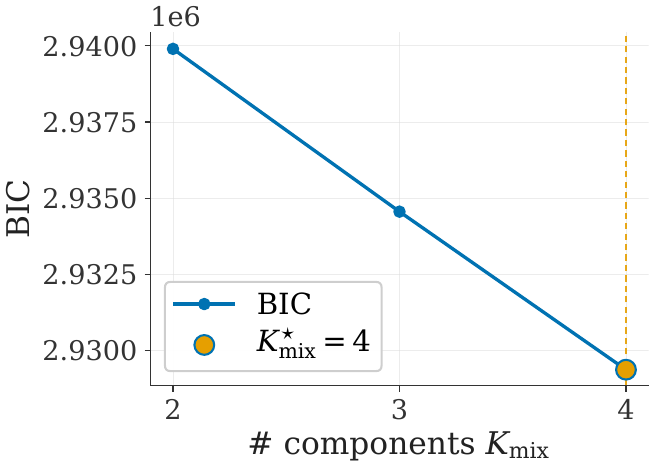}\\[-1mm]
\scriptsize (b) BIC model selection
\end{minipage}
\vspace{2mm}
\begin{minipage}[t]{0.48\linewidth}
\centering
\includegraphics[width=\linewidth]{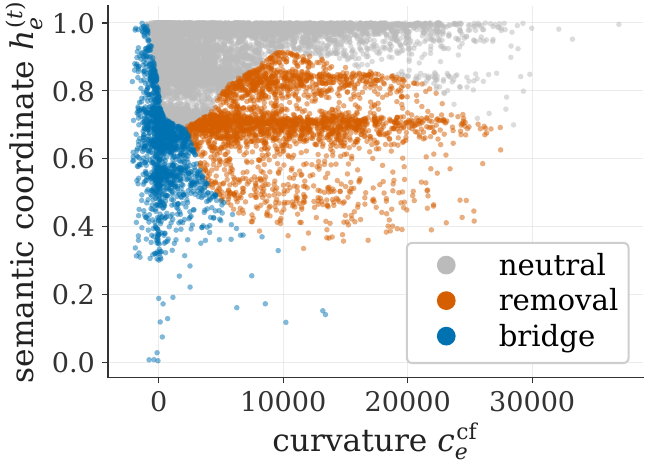}\\[-1mm]
\scriptsize (c) Curvature versus semantic coordinate
\end{minipage}\hfill
\begin{minipage}[t]{0.48\linewidth}
\centering
\includegraphics[width=\linewidth]{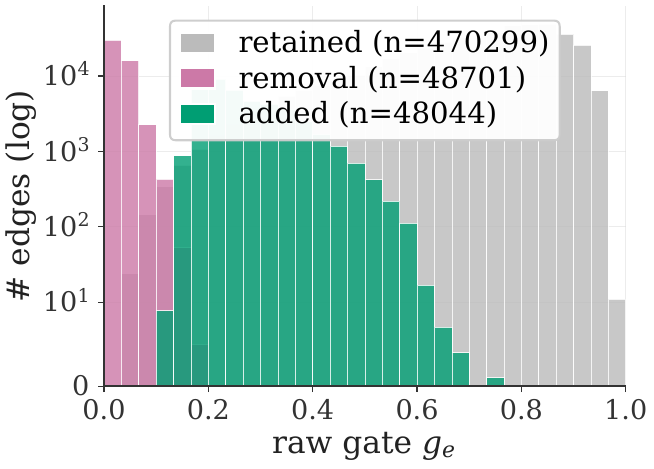}\\[-1mm]
\scriptsize (d) Learned gates by edit status
\end{minipage}
\vspace{1mm}
\small \textbf{Tolokers (519K edges, binary)}
\end{minipage}\hfill
\begin{minipage}[t]{0.49\linewidth}
\centering
\textbf{Questions: \acure-GATv2}\\[2mm]
\begin{minipage}[t]{0.48\linewidth}
\centering
\includegraphics[width=\linewidth]{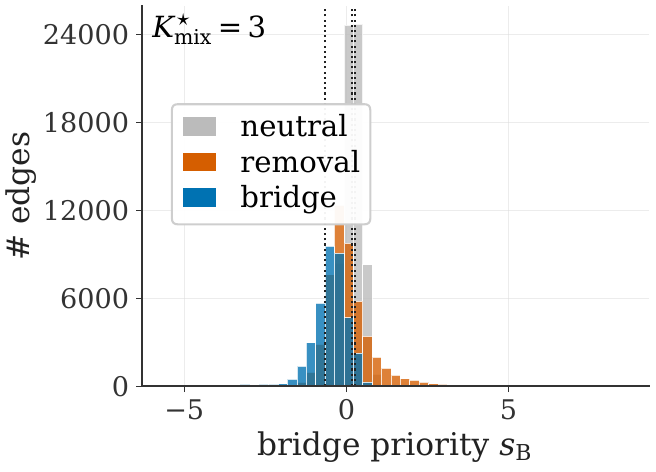}\\[-1mm]
\scriptsize (a) Bridge priority, $K_{\mathrm{mix}}^{\star}=3$
\end{minipage}\hfill
\begin{minipage}[t]{0.48\linewidth}
\centering
\includegraphics[width=\linewidth]{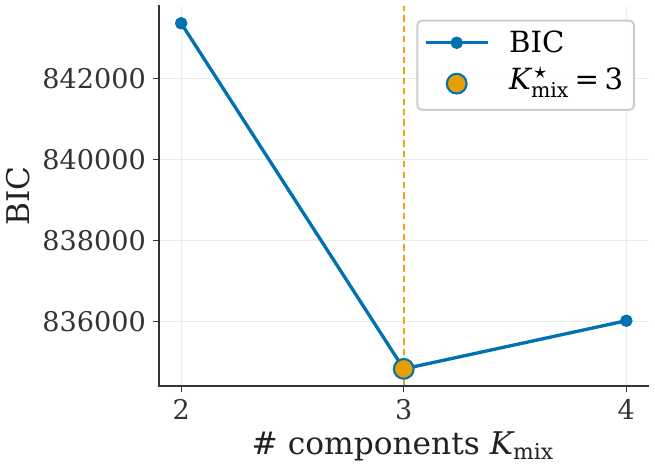}\\[-1mm]
\scriptsize (b) BIC model selection
\end{minipage}
\vspace{2mm}
\begin{minipage}[t]{0.48\linewidth}
\centering
\includegraphics[width=\linewidth]{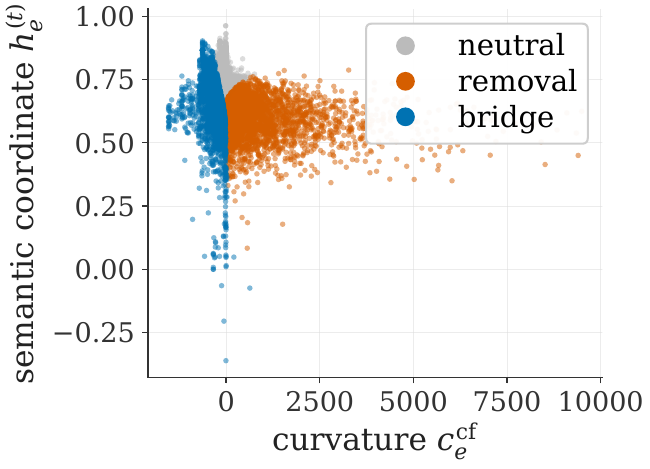}\\[-1mm]
\scriptsize (c) Curvature versus semantic coordinate
\end{minipage}\hfill
\begin{minipage}[t]{0.48\linewidth}
\centering
\includegraphics[width=\linewidth]{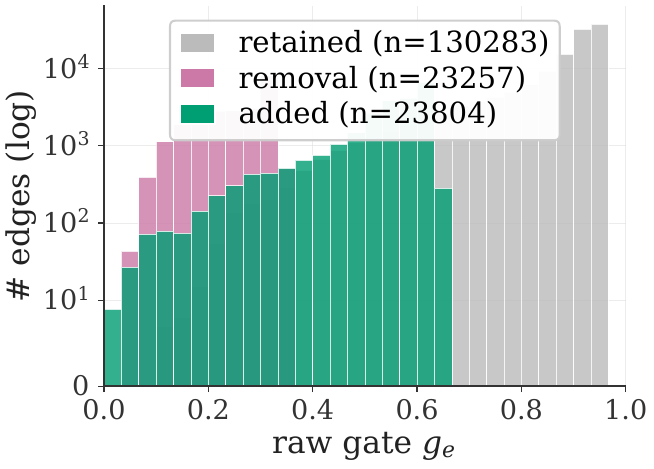}\\[-1mm]
\scriptsize (d) Learned gates by edit status
\end{minipage}
\vspace{1mm}
\small \textbf{Questions (153K edges, binary)}
\end{minipage}
\caption{Partition diagnostics of \acure-GATv2 on Tolokers and Questions (split 0, seed 0, $t=2$).}
\label{fig:partition-dense}
\end{figure*}

\Cref{fig:partition} presents four views of the Roman-Empire diagnostic for \acure-GATv2 and \acure-GCN: the bridge-priority distribution, the BIC curve over candidate mixture sizes, the curvature--semantic plane, and the learned gate distribution by edit status. \Cref{fig:partition-dense} applies the same four views of \acure-GATv2 to Tolokers and Questions, enabling a direct comparison across graphs with different sizes, densities, and homophily characteristics. The Roman-Empire panels of \acure-GATv2 correspond to split 0, seed 0 at the validation-selected checkpoint (epoch 256), after the second refinement event ($t=2$), where BIC selects $K_{\mathrm{mix}}^\star=4$. For this run, the initial partition selects $K_{\mathrm{mix}}^\star=3$ at $t=0$, whereas both refinement events select $K_{\mathrm{mix}}^\star=4$. This pattern agrees with \Cref{tab:bic-aggregate}, where the initial selections are reported separately from the aggregate over $t\in\{0,1,2\}$. The \acure-GCN panels of the same split and seed correspond to epoch 496, also after the second refinement event, where BIC selects $K_{\mathrm{mix}}^\star=3$, in line with the 42 of 45 partition events that select three components for this backbone in \Cref{tab:bic-aggregate}. The displayed Tolokers diagnostic selects $K_{\mathrm{mix}}^\star=4$, as \acure-GATv2 does on Roman-Empire, and the Questions diagnostic selects $K_{\mathrm{mix}}^\star=3$. The two-dimensional scatter plots further show that the partition is not reducible to either curvature or semantic evidence alone, because the role regions overlap on individual axes but are more structured in the joint plane.

In these panels, the semantic axis at event $t$ shows $h_e^{(t)}$, and the bridge priority $s_{\mathrm B}$ of \cref{eq:joint-score} is computed with $\widetilde h_e^{(t)}$. The partition panels use the roles bridge, removal, and neutral. The gate histograms instead group edges by their final edit status as retained, removal, or added. In the histograms, removal denotes removal-role edges whose raw gates are evaluated for the alignment loss before they are excluded from the rewired support.

In panel (a), bridge edges concentrate at low values of $s_{\mathrm B}$, whereas removal-role edges lie in the middle of this axis and overlap with neutral edges, because removal is ranked by $s_{\mathrm D}$ rather than by $s_{\mathrm B}$. The BIC curves in panel (b) differ across graphs. On Questions and for \acure-GCN on Roman-Empire, BIC reaches a clear minimum at three components. For \acure-GATv2 on Roman-Empire, the four-component model is only marginally better than the three-component model, and on Tolokers, BIC still decreases at the largest candidate value, so the selection there is bounded by the candidate set. The curvature scales in panel (c) also differ markedly. On the sparse Roman-Empire graph, $c_e^{\mathrm{cf}}$ takes a narrow range of small integers. On the dense Tolokers graph, many edges lie in triangles and reach curvature values in the tens of thousands. Because both coordinates are rank-transformed before mixture fitting, these scale differences do not affect the partition. In all graphs, bridge edges occupy the low-curvature region with weaker semantic agreement, while removal-role edges occupy the high-curvature region. In panel (d), removal-role edges receive the lowest gates in every panel, and added edges tend to receive lower gates than retained edges. For \acure-GCN, the gates of retained and added edges spread over the whole unit interval, but almost all removal-role gates stay close to zero. On Questions, however, removal-role gates extend to about 0.35 and overlap with those of added edges, so the separation is weaker on this graph. The legends further show that the realized edits respect the 20\% caps. \acure-GATv2 removes or adds 8 to 10\% of the edges on Roman-Empire and Tolokers and about 15\% on Questions. \acure-GCN removes 10.5\% of the Roman-Empire edges and reaches the addition cap.

The histograms suggest role-conditioned gate behavior, and the 15-run summaries in \Cref{tab:raw-gates} provide aggregate evidence on Roman-Empire and Minesweeper. Across both backbones and both datasets, edges assigned to the removal role receive the smallest gates. For example, the mean removal-role gate is 0.003 for \acure-GCN on Roman-Empire and 0.014 on Minesweeper, compared with retained-edge means of 0.483 and 0.434. Added edges receive intermediate gates rather than being accepted uniformly. The same ordering holds for GATv2, although its gates over all edges are larger. These results are consistent with the intended interpretation of the DEG gates as a reliability mechanism, in which the partition proposes edge roles and learning determines how strongly each retained or added edge contributes.

\begin{table}[t]
\caption{Raw gates $g_e$ by edge category at the validation-selected checkpoint (mean $\pm$ standard deviation of the run-level means over 15 runs).}
\label{tab:raw-gates}
\centering
\small
\setlength{\tabcolsep}{3.5pt}
\resizebox{\columnwidth}{!}{%
\begin{tabular}{@{}llcccc@{}}
\toprule
Dataset & Backbone & Retained & Removal & Added & All \\
\midrule
Roman-Emp. & GCN & 0.483 $\pm$ 0.115 & 0.003 $\pm$ 0.003
& 0.202 $\pm$ 0.021 & 0.391 $\pm$ 0.084 \\
Roman-Emp. & GATv2 & 0.601 $\pm$ 0.180 & 0.009 $\pm$ 0.008
& 0.125 $\pm$ 0.078 & 0.489 $\pm$ 0.158 \\
Minesweep. & GCN & 0.434 $\pm$ 0.134 & 0.014 $\pm$ 0.005
& 0.226 $\pm$ 0.012 & 0.371 $\pm$ 0.097 \\
Minesweep. & GATv2 & 0.852 $\pm$ 0.032 & 0.055 $\pm$ 0.047
& 0.301 $\pm$ 0.050 & 0.747 $\pm$ 0.033 \\
\bottomrule
\end{tabular}%
}
\end{table}

\section{Conclusion}\label{sec:conclusion}

This work introduced \acure, an adaptive graph-rewiring framework for heterophilic node classification. Rather than treating curvature as an isolated topology-editing signal, \acure\ combines structural and semantic edge evidence and uses a BIC-selected GMM to infer latent edge roles. It constrains topology updates, learns role-aware edge gates, refines semantic evidence during training, and fuses the original and rewired views with a hop-separated expert view that receives a node-level curvature profile. This design separates the proposal of graph edits from the learned decision of how much each view and edge should contribute to a node's prediction.

The experiments show that the framework transfers across four distinct message-passing operators. Relative to their matched vanilla backbones, \acure-GCN, \acure-GATv2, \acure-FAGCN, and \acure-GraphSAGE improve on all five heterophilic datasets, and all 20 paired split-level differences remain significant after Holm adjustment. The gains range from 0.97 ROC-AUC points for GraphSAGE on Minesweeper to 31.07 accuracy points for GCN on Roman-Empire and are largest for the weakest backbones. In the comparison across all evaluated methods, \acure\ variants obtain the highest and second-highest means on all five heterophilic datasets. On the homophilic Cora control, the variants improve on their backbones by at most 1.70 points. These margins are smaller than in most heterophilic comparisons, consistent with the main benefit of \acure\ arising on graphs whose original neighborhoods are not already well aligned with the prediction task.

The supporting analyses indicate where these gains originate, and on Roman-Empire, they identify the expert view as the dominant component. Removing its curvature profile costs 3.81 points, and a profile computed from node degree alone or from curvature permuted across edges costs 1.44 and 1.66 points, respectively. Five alternative expert designs, including a shared-backbone ego view, lower accuracy or ROC-AUC by 1.05 to 15.81 points with GCN on the three tested datasets. With GraphSAGE, they lose more than one point only on Roman-Empire. The contribution of topology editing is smaller on Roman-Empire, where \acure-GCN is significantly better than budget-matched random edits but performs comparably to random edits drawn from its own edit domains. Aggregate BIC diagnostics show that the selected complexity can change across refinements and that Auto-BIC performs comparably to fixed $K_{\mathrm{mix}}$, although no validation or test performance is used to choose the mixture size. Gate diagnostics across 15 runs further show that removal-role edges consistently receive much lower gates than retained and added edges. Finally, the 15-run sensitivity ranges of 0.06 and 0.24 points for the tested score weights and candidate counts support local robustness around the reported configuration.

\paragraph{Limitations and future work}
The evaluation focuses on transductive node classification over five heterophilic benchmarks and one homophilic control. Extending it to further graph domains, inductive settings, link prediction, and graph classification would clarify the breadth of the framework. The component analysis uses one backbone on Roman-Empire, and the expert-view comparison covers three datasets and two backbones, so a wider study could show more precisely when constrained rewiring adds to the expert view and how the two can be coupled more closely. The mixture size is searched over $\{2,3,4\}$, and the sensitivity study varies the score weight and candidate count on Roman-Empire. A broader search range and further analyses of the posterior threshold, edit safeguards, and refinement schedule would give a fuller picture of robustness. Curvature computation and repeated partition updates also add computational cost beyond a vanilla backbone, and scalable curvature approximations with incremental updates are a natural direction for larger or evolving graphs. In addition, a formal analysis linking the structural--semantic partition, the learned gates, and node-wise routing to information propagation would complement the empirical findings.

\paragraph{CRediT authorship contribution statement}
{Truong Viet Vu:} Conceptualization, Methodology, Software, Validation, Investigation, Data curation, Visualization, Writing -- original draft. {Ngo Hoang Tu:} Data curation, Investigation, Visualization, Conceptualization, Methodology, Writing -- review \& editing, Supervision, Project administration. {Tran Thien Thanh:} Formal analysis, Writing -- review \& editing. {Vo Nguyen Quoc Bao:} Formal analysis, Writing -- review \& editing, Supervision. {Nguyen Thai Anh:} Conceptualization, Methodology, Writing -- review \& editing, Supervision, Funding acquisition.

\paragraph{Declaration of competing interest}
The authors declare that they have no known competing financial interests or personal relationships that could have appeared to influence the work reported in this paper.

\paragraph{Data availability}
The datasets analyzed in this study are publicly available benchmarks. Roman-Empire, Amazon-Ratings, Minesweeper, Tolokers, and Questions were released by \citet{platonov2023critical} (\url{https://github.com/yandex-research/heterophilous-graphs}). Cora was released by \citet{sen2008collective}, and its standard split follows \citet{yang2016revisiting} (\url{https://github.com/kimiyoung/planetoid}).

\paragraph{Declaration of generative AI and AI-assisted technologies in the manuscript preparation process}
During the preparation of this work, the authors used Claude (Anthropic) to improve the language and readability of the manuscript. After using this tool, the authors reviewed and edited the content as needed and take full responsibility for the content of the published article.

\paragraph{Acknowledgements}
This research is funded by Van Lang University, Vietnam under grant number VLU-2604-DT-VLT-KCT-GV-0140.

\bibliographystyle{elsarticle-harv}

\bibliography{references}

\end{document}